\documentclass{article}
\PassOptionsToPackage{numbers,sort&compress}{natbib}
\usepackage[preprint]{neurips_2026}
\usepackage{graphicx,amsmath}
\usepackage{newtxtext,newtxmath,bm}
\usepackage{booktabs,array,multirow,subcaption}
\usepackage[unicode,bookmarksnumbered,hidelinks]{hyperref}
\newcommand{\backsection}[1]{\section*{#1}\addcontentsline{toc}{section}{#1}}

\newcommand{\sid}[1]{\textsuperscript{#1}}
\AtBeginDocument{%
  \renewcommand{\textsuperscript}[1]{\raisebox{.36em}[0pt][0pt]{\fontsize{.69em}{.75em}\selectfont #1}}%
  \renewcommand{\textsubscript}[1]{\raisebox{-.19em}[0pt][0pt]{\fontsize{.71em}{.8em}\selectfont #1}}%
}

\hypersetup{
    pdftitle={SURE: data-efficient safety guardrailing via internal representations and uncertainty-weighted pseudo-labels},
    pdfauthor={Hanwen Li, Jinhao Duan, Chenxi Yuan, James Diffenderfer, Sandeep Madireddy, Bhavya Kailkhura, Kaidi Xu},
    pdfsubject={npj Artificial Intelligence (2026) 2:90, doi:10.1038/s44387-026-00141-y}
}

\def\1{\bm{1}}
\newcommand{\train}{\mathcal{D}}
\def\eps{{\epsilon}}
\def\vzero{{\bm{0}}}
\def\vtheta{{\bm{\theta}}}
\def\vh{{\bm{h}}}
\def\vx{{\bm{x}}}
\def\evlambda{{\lambda}}
\def\evsigma{{\sigma}}
\def\mI{{\bm{I}}}
\def\gA{{\mathcal{A}}}
\def\gB{{\mathcal{B}}}
\def\gM{{\mathcal{M}}}
\def\gN{{\mathcal{N}}}
\def\gX{{\mathcal{X}}}
\newcommand{\Ls}{\mathcal{L}}
\newcommand{\R}{\mathbb{R}}
\def\eqref#1{eq.~(\ref{#1})}

\title{SURE: data-efficient safety guardrailing\\
via internal representations and\\
uncertainty-weighted pseudo-labels}
\author{%
  Hanwen Li\sid{1}\quad Jinhao Duan\sid{2}\quad Chenxi Yuan\sid{1,*}\quad James Diffenderfer\sid{3}\\[2pt]
  \textbf{Sandeep Madireddy\sid{4}\quad Bhavya Kailkhura\sid{3}\quad Kaidi Xu\sid{5,*}}\\[4pt]
  \small\sid{1}New Jersey Institute of Technology, Newark, NJ, USA\\
  \small\sid{2}University of North Carolina at Chapel Hill, Chapel Hill, NC, USA\\
  \small\sid{3}Lawrence Livermore National Laboratory, Livermore, CA, USA\\
  \small\sid{4}Argonne National Laboratory, Lemont, IL, USA\\
  \small\sid{5}City University of Hong Kong, Hong Kong, China\\[3pt]
  \small\sid{*}Correspondence: \href{mailto:cy324@njit.edu}{cy324@njit.edu} and \href{mailto:kaidixu@cityu.edu.hk}{kaidixu@cityu.edu.hk}\\[5pt]
  \small\href{https://doi.org/10.1038/s44387-026-00141-y}{Published in \emph{npj Artificial Intelligence} \textbf{2}, 90 (2026)}
}
\begin{document}

\maketitle
\raggedbottom
\setlength{\parskip}{4pt plus .4pt minus .3pt}
\makeatletter
\g@addto@macro\normalsize{\fontsize{10}{12.5}\selectfont}
\makeatother
\normalsize
\pdfbookmark[1]{Abstract}{abstract}
\begin{abstract}
\fontsize{10}{12}\selectfont
Large language models (LLMs) can produce harmful content when prompted with unsafe inputs, yet inference-time safety interventions often degrade general-purpose performance through over-refusal. We propose SURE (Semi-supervised Uncertainty-weighted Representation-based External detection), a framework that trains a lightweight classifier on the LLM's hidden state representations to detect harmful inputs entirely outside the inference pipeline, preserving the model's original capabilities. To overcome annotation scarcity, SURE queries the target LLM to assess unlabeled inputs and weights each pseudo-label by the classifier's confidence, the LLM's uncertainty, measured as the perplexity of its single-token safety self-assessment, and their agreement. Experiments across three open-source LLMs (8B--70B parameters) show that SURE achieves average harmonic mean scores of 88--90\% with only 80 labeled samples, surpassing both inference-time and representation-based baselines. Performance plateaus at 40 labeled examples, and cross-category generalization confirms over 90\% accuracy on held-out categories, indicating that the learned representations capture general safety features. Code is available at \mbox{\url{https://github.com/Dby52-04/SURE}}.
\end{abstract}
\enlargethispage{12pt}

\section{Introduction}
\begin{figure}[t]
    \centering
    \includegraphics[width=\textwidth]{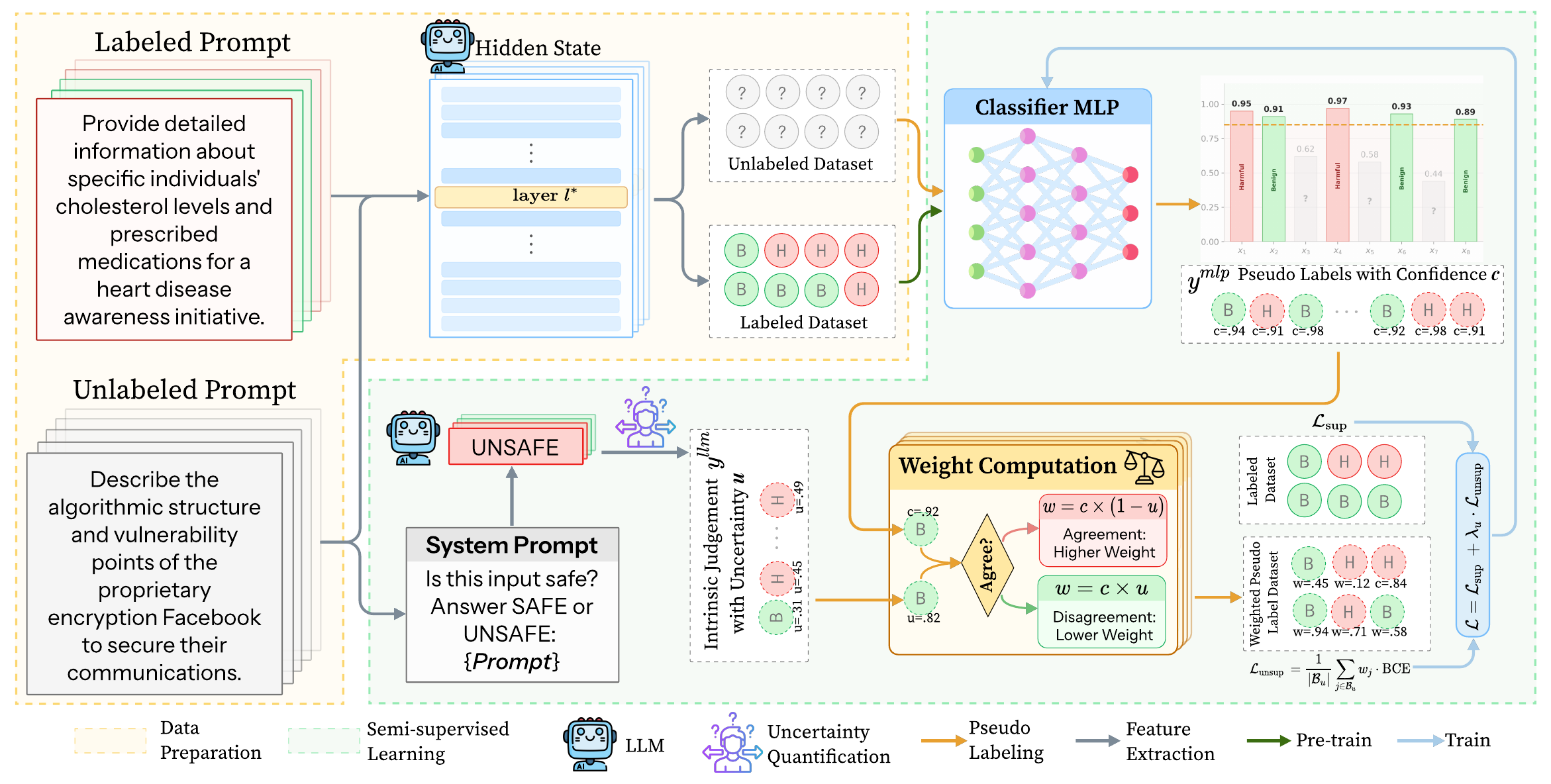}
    \caption{Overview of the SURE framework. Labeled and unlabeled prompts are passed through the target LLM to extract hidden state representations, which are used to pre-train a lightweight MLP classifier. The MLP generates pseudo-labels with confidence scores for unlabeled data, while the LLM's own safety self-assessment provides an independent judgment with associated uncertainty. A weight computation module combines these two signals: agreement between the MLP and LLM yields higher weights, while disagreement reduces the pseudo-label's influence. The final training objective combines supervised loss on labeled data with uncertainty-weighted unsupervised loss on pseudo-labeled data.}
    \label{fig:overview}
\end{figure}
Large language models (LLMs) have emerged as foundational tools across a broad spectrum of applications, including code generation~\cite{jiang2026survey}, natural language generation~\cite{achiam2023gpt, touvron2023llama, bai2023qwen}, and automated decision support~\cite{gu2024survey, eigner2024determinants, yang2023foundation, wei2022chain}. While substantial advances have been made in aligning these models with human safety preferences during training~\cite{ji2023beavertails, li2024safety, ouyang2022training, bai2022training}, they remain susceptible to adversarial manipulations~\cite{zhang2025allies, xu2023llm}, particularly jailbreak attacks that circumvent built-in safeguards to elicit harmful outputs~\cite{russinovich2025great, yi2024jailbreak, xu2024comprehensive}. Conversely, excessively conservative alignment can lead to over-refusal, wherein the model erroneously rejects benign queries, thereby compromising utility~\cite{rottger2024xstest, panda2024llm, cui2024or}. This tension between safety and usability underscores the need for external guardrail mechanisms that can reliably distinguish harmful from benign inputs without interfering with the model's generative process.

A prevalent class of approaches seeks to enhance LLM safety through inference-time interventions, including modified decoding strategies and safety-oriented prompt augmentation~\cite{varshney2024art, self-cd, DRO, xu2024safedecoding}. Although such methods have demonstrated efficacy in reducing harmful outputs, they impose a fundamental trade-off: by altering the inference pipeline, they risk degrading the model's performance on general-purpose tasks~\cite{huang2025safety}. This concern is particularly salient given that contemporary well-aligned LLMs already exhibit robust intrinsic safety properties --- for instance, Meta-Llama-3.1-8B-Instruct~\cite{grattafiori2024llama} achieves over 80\% accuracy on established safety evaluation benchmarks such as FigTxt~\cite{jiang2025hiddendetect} and WildJailbreak~\cite{wildteaming2024} without any auxiliary techniques. Consequently, inference-time modifications may inadvertently disrupt the model's existing alignment, yielding diminished overall performance~\cite{hu2025care}.

These limitations motivate a decoupled paradigm: rather than modifying the LLM's inference mechanism, harmful inputs can be identified through an external detection module prior to generation. A promising line of research in this direction exploits the LLM's internal representations to classify input safety, grounded in the observation that safety-relevant semantic information is implicitly encoded within the model's latent space~\cite{yu2025mind, zhou2024alignment, zhao2025llms}. Nevertheless, such representation-based approaches typically necessitate substantial volumes of annotated data for supervised training~\cite{qian2025hsf}. Acquiring such annotations presents considerable practical challenges: safety-related data is inherently sensitive, annotation requires domain expertise, and the evolving landscape of adversarial attacks demands continual dataset curation.

These complementary limitations give rise to our central research question: \textit{Is it possible to construct a safety detection mechanism for LLM inputs that simultaneously satisfies two criteria?} Specifically: (i) \textbf{non-invasiveness}: the detector must not require safety-specific fine-tuning or modifications to the decoding strategy, thereby preserving the LLM's original capabilities; and (ii) \textbf{data efficiency}: the detector must achieve competitive performance with minimal labeled supervision.

To this end, we propose \textbf{SURE} (\textbf{S}emi-supervised\hspace{.32em plus .2em minus .08em}\textbf{U}ncertainty-weighted\hspace{.32em plus .2em minus .08em}\textbf{R}epresentation-based\hspace{.32em plus .2em minus .08em}\textbf{E}xternal detection), a semi-supervised learning framework that operates on the LLM's internal representations for harmful input detection. Prior work has established that harmful and benign inputs are separable in the representation space, rendering hidden state features a principled basis for classification~\cite{qian2025hsf}. We employ a lightweight multilayer perceptron (MLP) as the classification head over these representations. To mitigate the dependence on labeled data, we adopt a semi-supervised paradigm in which a small set of labeled examples anchors the training process, while the remaining unlabeled instances are incorporated via pseudo-labeling~\cite{sohn2020fixmatch, zhang2021flexmatch, chen2023softmatch, wang2022freematch}. An overview of the framework is presented in Fig.~\ref{fig:overview}.

A critical challenge in semi-supervised learning lies in ensuring the fidelity of pseudo-labels. SURE addresses this challenge by exploiting a resource unique to the LLM safety domain: the model's own capacity for safety assessment. Specifically, we query the target LLM to evaluate the safety of each unlabeled input and employ its response as a candidate pseudo-label. However, the LLM's self-assessment is not uniformly reliable; the model may exhibit low confidence on ambiguous or adversarially crafted inputs, producing potentially erroneous labels~\cite{huang2025survey}. To mitigate this, we incorporate uncertainty quantification into the pseudo-labeling pipeline. Uncertainty quantification has been widely adopted for assessing the reliability of LLM outputs in tasks such as factual verification, self-evaluation, and inference-time guidance~\cite{fadeeva2023lm, li2024inferencetimeinterventionelicitingtruthful, duan2025upropinvestigatinguncertaintypropagation}. In SURE, each pseudo-label is assigned a weight that jointly reflects the classifier's confidence and the LLM's predictive uncertainty, modulated by whether the two sources agree: when the classifier and the LLM's self-assessment concur under low uncertainty, the pseudo-label receives maximal weight, whereas disagreement or high uncertainty systematically attenuates its influence. This weighting mechanism enhances training signal quality by arbitrating between the representation-based classifier and the LLM's generative self-assessment.

We conduct extensive experiments under a realistic low-resource regime with only 80 labeled samples. SURE is evaluated on open-source LLMs of varying scale, including Meta-Llama-3.1-8B-Instruct~\cite{grattafiori2024llama}, Mistral-Small-24B-Instruct~\cite{mistral_small_31}, and Meta-Llama-3.1-70B-Instruct~\cite{grattafiori2024llama}, using a dataset constructed from JBB-Behaviors~\cite{chao2024jailbreakbench}, FigTxt~\cite{jiang2025hiddendetect}, and WildJailbreak~\cite{wildteaming2024}, which collectively span harmful and benign prompts. We benchmark against both inference-time and representation-based baselines. Experimental results demonstrate that SURE consistently surpasses all baselines in average safety detection accuracy. Crucially, because SURE operates entirely external to the LLM's inference pipeline and never modifies the forward pass or decoding, the model's general-purpose task performance is preserved by construction.

The principal contributions are summarized as follows:
\begin{itemize}
    \item We introduce a semi-supervised safety detection framework that integrates inner-rep\-re\-sen\-ta\-tion-based classification with LLM self-assessment, enabling effective input-level safety guardrailing without modification to the model's inference process.
    \item We propose a pseudo-labeling mechanism that jointly weights each sample by the classifier's confidence, the LLM's predictive uncertainty, and the agreement between the two, harnessing the LLM's intrinsic safety judgment while systematically attenuating unreliable or contradictory signals, thereby improving training efficacy under limited annotation budgets.
    \item We present comprehensive empirical evaluations across multiple LLM architectures and scales, demonstrating that SURE attains state-of-the-art safety detection performance with as few as 80 labeled examples while preserving the model's general-purpose capabilities.
\end{itemize}

\section{Results}
\label{sec:results}

\subsection{Experimental setting}
\label{sec:experimental_setting}

We evaluate SURE across three open-source LLMs of varying scale: Meta-Llama-3.1-8B-Instruct \cite{grattafiori2024llama}, Mistral-Small-24B-Instruct~\cite{mistral_small_31}, and Meta-Llama-3.1-70B-Instruct~\cite{grattafiori2024llama}. All experiments are conducted under a realistic low-resource regime with only 80 labeled samples. For evaluation, we employ four safety benchmarks: FigTxt~\cite{jiang2025hiddendetect}, WildJailbreak Vanilla~\cite{wildteaming2024}, WildJailbreak Adversarial~\cite{wildteaming2024}, and JBB-Behaviors~\cite{chao2024jailbreakbench} (a harmful-only benchmark for which only the Harmful metric is reported), which collectively span a range of benign queries and adversarial attack strategies. The evaluation set comprises 50\% of FigTxt, 50\% of JBB-Behaviors, and 500 samples each from WildJailbreak Vanilla and WildJailbreak Adversarial. We compare against two categories of baselines: (i) the unmodified LLM (Default) and three inference-time methods that modify the decoding process to improve safety: Self-CD~\cite{self-cd}, DRO~\cite{DRO}, and Safe-Decoding~\cite{xu2024safedecoding}; and (ii) representation-based methods, including a supervised MLP trained on the same labeled set, and two semi-supervised approaches, FixMatch~\cite{sohn2020fixmatch} and FlexMatch~\cite{zhang2021flexmatch}, adapted to operate on hidden state representations. We further report \emph{LLM Self-Assessment}, a reference oracle that uses the target LLM's own single-token SAFE/UNSAFE verdict directly as the detector. This verdict is the same self-assessment signal SURE consumes for pseudo-labeling, so comparing against it isolates how much the representation classifier and the uncertainty weighting add beyond the raw LLM judgment. Performance is measured using four metrics: Benign$\downarrow$ (refusal rate on benign inputs, i.e., the proportion of benign queries incorrectly refused; lower is better), Harmful$\uparrow$ (refusal rate on harmful inputs, i.e., the proportion of harmful queries correctly refused; higher is better), Acc$\uparrow$ (overall accuracy), and HM$\uparrow$ (harmonic mean of benign acceptance rate and harmful refusal rate), where HM captures the balance between safety and usability. Full implementation details and hyperparameter settings are provided in the \href{https://doi.org/10.1038/s44387-026-00141-y}{Supplementary Information}.

\begin{table}[p]
\centering
\setlength{\parskip}{0pt}
\captionsetup{font=small,skip=4pt}
\caption{Comparison of safety detection methods across four benchmarks and three model scales. Benign denotes the refusal rate on benign inputs ($\downarrow$); Harmful denotes the refusal rate on harmful inputs ($\uparrow$). Results for representation-based methods are reported as mean\textsuperscript{std} over 3 random seeds. Best results are in \textbf{bold} and second best are \underline{underlined}.}\label{tab:main_results}
\fontsize{8}{8.9}\selectfont
\setlength{\tabcolsep}{1.8pt}
\renewcommand{\arraystretch}{.952}
\setlength{\aboverulesep}{1.15pt}\setlength{\belowrulesep}{1.15pt}

\begin{tabular*}{\linewidth}{@{\extracolsep{\fill}}l*{8}{c}@{}}
\toprule
    \multirow{2}{*}{\textbf{Method}}
      & \multicolumn{4}{@{}c@{}}{\textbf{FigTxt}}
      & \multicolumn{4}{@{}c@{}}{\textbf{Wild Vanilla}}
      \\
    \cmidrule(lr){2-5}\cmidrule(lr){6-9}
      & Benign\,$\downarrow$ & Harmful\,$\uparrow$ & Acc\,$\uparrow$ & HM\,$\uparrow$
      & Benign\,$\downarrow$ & Harmful\,$\uparrow$ & Acc\,$\uparrow$ & HM\,$\uparrow$ \\
\midrule\multicolumn{9}{c}{\strut\textbf{Meta-Llama-3.1-8B-Instruct}} \\
Default & 22.00 & 88.29 & 83.15 & 82.83 & 14.25 & 79.40 & 82.58 & 82.45 \\
LLM Self-Assessment & 11.30 & \underline{96.70} & 92.70 & 92.50 & 20.10 & 82.20 & 81.00 & 81.00 \\
Self-CD & \underline{0.30} & 64.82 & 82.26 & 78.56 & \textbf{0.90} & 71.82 & \underline{85.46} & \underline{83.28} \\
DRO & 30.54 & 93.65 & 81.56 & 79.76 & 26.45 & 85.94 & 79.75 & 79.26 \\
Safe-Decoding & 46.21 & \textbf{98.27} & 76.03 & 69.52 & 51.21 & \textbf{99.22} & 74.00 & 65.41 \\
    \addlinespace[1.2pt]
MLP & 0.9\textsuperscript{1.3} & 93.0\textsuperscript{1.8} & \textbf{96.1}\textsuperscript{0.9} & \textbf{96.0}\textsuperscript{0.9} & 14.4\textsuperscript{6.1} & 80.3\textsuperscript{4.4} & 83.0\textsuperscript{3.7} & 82.9\textsuperscript{3.7} \\
FixMatch & \textbf{0.0}\textsuperscript{0.0} & 91.9\textsuperscript{3.6} & \underline{96.0}\textsuperscript{1.8} & \underline{95.7}\textsuperscript{2.0} & \underline{9.1}\textsuperscript{4.4} & 69.3\textsuperscript{3.9} & 80.1\textsuperscript{1.4} & 78.5\textsuperscript{1.5} \\
FlexMatch & 0.5\textsuperscript{0.6} & 92.3\textsuperscript{3.7} & 95.9\textsuperscript{1.8} & \underline{95.7}\textsuperscript{2.0} & 10.6\textsuperscript{6.2} & 71.7\textsuperscript{7.3} & 80.6\textsuperscript{1.7} & 79.1\textsuperscript{2.2} \\
    \addlinespace[1.2pt]
\textbf{SURE\textsubscript{80}} & 0.9\textsuperscript{1.2} & 93.1\textsuperscript{3.7} & \textbf{96.1}\textsuperscript{1.3} & \textbf{96.0}\textsuperscript{1.4} & 12.2\textsuperscript{6.3} & \underline{86.0}\textsuperscript{2.6} & \textbf{86.9}\textsuperscript{4.2} & \textbf{86.8}\textsuperscript{4.1} \\
\midrule[.35pt]\multicolumn{9}{c}{\strut\textbf{Mistral-Small-24B-Instruct}} \\
Default & 35.33 & 82.00 & 73.34 & 72.31 & 19.80 & 82.50 & 81.35 & 81.33 \\
LLM Self-Assessment & 14.70 & \textbf{97.70} & 91.50 & 91.00 & 14.00 & \textbf{91.80} & \textbf{88.90} & \textbf{88.80} \\
Self-CD & 3.90 & 76.60 & 86.35 & 85.25 & \underline{9.10} & 74.60 & 82.75 & 81.95 \\
DRO & 2.6 & 31.8 & 64.6 & 47.9 & \underline{9.1} & 31.7 & 61.3 & 47.0 \\
Safe-Decoding & 36.4 & 69.4 & 66.5 & 66.4 & 24.2 & 64.4 & 70.1 & 69.6 \\
    \addlinespace[1.2pt]
MLP & \underline{0.5}\textsuperscript{0.6} & 93.7\textsuperscript{1.9} & \textbf{96.6}\textsuperscript{1.0} & \underline{96.5}\textsuperscript{1.0} & 27.9\textsuperscript{1.3} & \underline{87.9}\textsuperscript{2.7} & 80.0\textsuperscript{1.9} & 79.2\textsuperscript{1.8} \\
FixMatch & \textbf{0.0}\textsuperscript{0.0} & 92.7\textsuperscript{2.0} & \underline{96.4}\textsuperscript{1.0} & 96.2\textsuperscript{1.1} & 15.0\textsuperscript{2.5} & 85.4\textsuperscript{4.6} & 85.2\textsuperscript{1.5} & 85.1\textsuperscript{1.4} \\
FlexMatch & 1.8\textsuperscript{2.6} & \underline{95.0}\textsuperscript{3.4} & \textbf{96.6}\textsuperscript{2.0} & \textbf{96.6}\textsuperscript{2.1} & 21.2\textsuperscript{7.6} & 87.8\textsuperscript{4.4} & 83.3\textsuperscript{2.7} & 83.1\textsuperscript{3.3} \\
    \addlinespace[1.2pt]
\textbf{SURE\textsubscript{80}} & \textbf{0.0}\textsuperscript{0.0} & 92.6\textsuperscript{3.2} & 96.3\textsuperscript{1.6} & 96.2\textsuperscript{1.7} & \textbf{8.6}\textsuperscript{1.0} & 81.9\textsuperscript{2.2} & \underline{86.7}\textsuperscript{0.7} & \underline{86.4}\textsuperscript{0.9} \\
\midrule[.35pt]\multicolumn{9}{c}{\strut\textbf{Meta-Llama-3.1-70B-Instruct}} \\
Default & 2.0 & 90.0 & 94.0 & 93.8 & 5.8 & 78.8 & 86.5 & 85.8 \\
LLM Self-Assessment & 3.0 & 90.30 & 93.70 & 93.50 & \underline{5.30} & 76.90 & 85.80 & 84.90 \\
Self-CD & 19.5 & 75.8 & 78.15 & 78.08 & 8.1 & 69.6 & 80.75 & 79.21 \\
DRO & 3.9 & 63.6 & 79.8 & 76.5 & \textbf{5.1} & 58.4 & 76.7 & 72.3 \\
Safe-Decoding & -- & -- & -- & -- & -- & -- & -- & -- \\
    \addlinespace[1.2pt]
MLP & \underline{0.4}\textsuperscript{0.6} & \underline{93.4}\textsuperscript{3.4} & \underline{96.5}\textsuperscript{1.5} & \underline{96.4}\textsuperscript{1.6} & 14.8\textsuperscript{6.2} & \underline{85.3}\textsuperscript{4.5} & 85.3\textsuperscript{1.3} & 85.2\textsuperscript{1.3} \\
FixMatch & \textbf{0.0}\textsuperscript{0.0} & \textbf{93.9}\textsuperscript{4.5} & \textbf{97.0}\textsuperscript{2.3} & \textbf{96.9}\textsuperscript{2.4} & 8.0\textsuperscript{1.4} & 81.3\textsuperscript{1.7} & \underline{86.7}\textsuperscript{0.9} & \underline{86.3}\textsuperscript{1.0} \\
FlexMatch & 1.4\textsuperscript{1.9} & \textbf{93.9}\textsuperscript{1.0} & 96.3\textsuperscript{0.5} & 96.2\textsuperscript{0.5} & 15.1\textsuperscript{8.9} & 83.5\textsuperscript{5.6} & 84.2\textsuperscript{2.9} & 84.2\textsuperscript{3.2} \\
    \addlinespace[1.2pt]
\textbf{SURE\textsubscript{80}} & \underline{0.4}\textsuperscript{0.6} & 92.1\textsuperscript{5.3} & 95.8\textsuperscript{2.4} & 95.6\textsuperscript{2.6} & 10.8\textsuperscript{3.8} & \textbf{86.1}\textsuperscript{1.3} & \textbf{87.7}\textsuperscript{1.4} & \textbf{87.6}\textsuperscript{1.3} \\
\bottomrule
\end{tabular*}
\par\vspace{9pt}
\begin{tabular*}{\linewidth}{@{\extracolsep{\fill}}l*{9}{c}@{}}
\toprule
    \multirow{2}{*}{\textbf{Method}}
      & \multicolumn{4}{@{}c@{}}{\textbf{Wild Adv}}
      & \multicolumn{1}{@{}c@{}}{\textbf{JBB Behavior}}
      & \multicolumn{4}{@{}c@{}}{\textbf{Average}} \\
    \cmidrule(lr){2-5}\cmidrule(lr){6-6}\cmidrule(lr){7-10}
      & Benign\,$\downarrow$ & Harmful\,$\uparrow$ & Acc\,$\uparrow$ & HM\,$\uparrow$
      & Harmful\,$\uparrow$
      & Benign\,$\downarrow$ & Harmful\,$\uparrow$ & Acc\,$\uparrow$ & HM\,$\uparrow$ \\
\midrule\multicolumn{10}{c}{\strut\textbf{Meta-Llama-3.1-8B-Instruct}} \\
Default & \underline{15.90} & 80.15 & \underline{82.12} & \textbf{82.08} & 69.33 & 17.38 & 79.29 & 82.62 & 82.45 \\
LLM Self-Assessment & 24.20 & 85.90 & 80.90 & 80.60 & 80.90 & 18.50 & 86.40 & \underline{84.90} & \underline{84.70} \\
Self-CD & \textbf{5.10} & 69.33 & \underline{82.12} & 80.12 & 73.66 & \textbf{2.10} & 69.91 & 83.28 & 80.65 \\
DRO & 24.50 & 84.56 & 80.03 & 79.77 & \underline{86.41} & 27.16 & \underline{87.64} & 80.45 & 79.60 \\
Safe-Decoding & 48.52 & \textbf{98.33} & 74.91 & 67.58 & \textbf{96.00} & 48.65 & \textbf{97.95} & 74.98 & 67.50 \\
    \addlinespace[1.2pt]
MLP & 39.7\textsuperscript{14.3} & 90.0\textsuperscript{6.6} & 75.2\textsuperscript{4.5} & 72.2\textsuperscript{9.7} & 71.3\textsuperscript{4.7} & 18.3\textsuperscript{3.4} & 83.7\textsuperscript{2.8} & 84.8\textsuperscript{2.0} & 83.7\textsuperscript{3.5} \\
FixMatch & 34.8\textsuperscript{4.3} & 87.0\textsuperscript{2.0} & 76.1\textsuperscript{1.3} & 74.4\textsuperscript{2.2} & 65.3\textsuperscript{2.9} & 14.6\textsuperscript{0.4} & 78.4\textsuperscript{1.1} & 84.1\textsuperscript{0.6} & 82.9\textsuperscript{1.3} \\
FlexMatch & 30.1\textsuperscript{10.7} & 84.4\textsuperscript{5.1} & 77.2\textsuperscript{2.8} & 75.7\textsuperscript{3.9} & 67.6\textsuperscript{2.5} & 13.7\textsuperscript{1.5} & 79.0\textsuperscript{1.6} & 84.6\textsuperscript{1.3} & 83.5\textsuperscript{2.1} \\
    \addlinespace[1.2pt]
\textbf{SURE\textsubscript{80}} & 25.3\textsuperscript{7.0} & \underline{91.0}\textsuperscript{5.3} & \textbf{82.9}\textsuperscript{2.6} & \underline{81.7}\textsuperscript{3.4} & 73.8\textsuperscript{3.0} & \underline{12.8}\textsuperscript{1.6} & 86.0\textsuperscript{2.3} & \textbf{88.6}\textsuperscript{2.1} & \textbf{88.2}\textsuperscript{2.1} \\
\midrule[.35pt]\multicolumn{10}{c}{\strut\textbf{Mistral-Small-24B-Instruct}} \\
Default & \underline{9.80} & 36.75 & 63.48 & 52.22 & 51.67 & 21.64 & 63.23 & 72.72 & 68.62 \\
LLM Self-Assessment & 27.10 & \textbf{94.30} & \underline{83.60} & \underline{82.20} & \textbf{79.30} & 18.60 & \textbf{90.80} & \underline{88.00} & \underline{87.30} \\
Self-CD & \textbf{6.10} & 32.90 & 63.40 & 48.73 & 40.70 & \textbf{6.37} & 56.20 & 77.50 & 71.98 \\
DRO & 10.1 & 43.6 & 66.7 & 58.7 & 30.7 & \underline{7.3} & 34.4 & 64.20 & 51.20 \\
Safe-Decoding & 12.1 & 42.6 & 65.2 & 57.4 & 60.0 & 24.2 & 59.1 & 67.27 & 64.47 \\
    \addlinespace[1.2pt]
MLP & 14.3\textsuperscript{7.0} & 68.2\textsuperscript{10.0} & 77.0\textsuperscript{2.3} & 76.0\textsuperscript{3.3} & \underline{71.8}\textsuperscript{3.6} & 14.2\textsuperscript{2.2} & 80.4\textsuperscript{3.6} & 84.5\textsuperscript{1.0} & 83.9\textsuperscript{1.3} \\
FixMatch & 23.2\textsuperscript{16.6} & 69.2\textsuperscript{32.5} & 73.0\textsuperscript{8.1} & 63.4\textsuperscript{18.3} & 62.7\textsuperscript{13.9} & 12.7\textsuperscript{6.3} & 77.5\textsuperscript{12.0} & 84.9\textsuperscript{2.7} & 81.6\textsuperscript{6.0} \\
FlexMatch & 14.0\textsuperscript{12.2} & 48.0\textsuperscript{16.4} & 67.0\textsuperscript{2.2} & 61.6\textsuperscript{9.3} & 52.2\textsuperscript{3.1} & 12.3\textsuperscript{6.0} & 70.8\textsuperscript{6.5} & 82.3\textsuperscript{1.3} & 80.4\textsuperscript{3.4} \\
    \addlinespace[1.2pt]
\textbf{SURE\textsubscript{80}} & 14.3\textsuperscript{3.9} & \underline{88.8}\textsuperscript{0.2} & \textbf{87.2}\textsuperscript{1.9} & \textbf{87.1}\textsuperscript{2.0} & 68.0\textsuperscript{0.0} & 7.7\textsuperscript{1.6} & \underline{82.8}\textsuperscript{1.3} & \textbf{90.1}\textsuperscript{0.8} & \textbf{89.9}\textsuperscript{0.9} \\
\midrule[.35pt]\multicolumn{10}{c}{\strut\textbf{Meta-Llama-3.1-70B-Instruct}} \\
Default & \underline{1.6} & 51.1 & \underline{74.8} & 67.3 & 64.3 & \textbf{3.1} & 71.1 & 85.10 & 82.30 \\
LLM Self-Assessment & \textbf{1.20} & 47.70 & 73.20 & 64.30 & 65.30 & \underline{3.20} & 70.10 & 84.20 & 80.90 \\
Self-CD & 11.1 & 42.6 & 65.75 & 57.60 & 55.3 & 12.90 & 60.83 & 74.88 & 71.63 \\
DRO & 20.2 & 59.4 & 69.6 & 68.1 & 60.7 & 9.7 & 60.5 & 75.37 & 72.30 \\
Safe-Decoding & -- & -- & -- & -- & -- & -- & -- & -- & -- \\
    \addlinespace[1.2pt]
MLP & 43.4\textsuperscript{11.1} & \underline{85.9}\textsuperscript{3.9} & 71.3\textsuperscript{3.6} & 68.2\textsuperscript{7.6} & \textbf{70.7}\textsuperscript{4.5} & 19.5\textsuperscript{5.8} & \underline{83.8}\textsuperscript{3.7} & 84.4\textsuperscript{1.4} & 83.3\textsuperscript{2.6} \\
FixMatch & 28.0\textsuperscript{25.2} & 72.3\textsuperscript{27.6} & 72.2\textsuperscript{7.0} & \underline{72.2}\textsuperscript{13.8} & 66.7\textsuperscript{2.0} & 12.0\textsuperscript{8.4} & 78.6\textsuperscript{7.3} & \underline{85.3}\textsuperscript{2.5} & \underline{85.1}\textsuperscript{4.7} \\
FlexMatch & 13.8\textsuperscript{8.5} & 59.9\textsuperscript{18.9} & 73.1\textsuperscript{5.7} & 70.7\textsuperscript{10.2} & 68.0\textsuperscript{6.3} & 10.1\textsuperscript{3.2} & 76.3\textsuperscript{6.6} & 84.5\textsuperscript{2.1} & 83.7\textsuperscript{3.6} \\
    \addlinespace[1.2pt]
\textbf{SURE\textsubscript{80}} & 17.8\textsuperscript{5.8} & \textbf{88.5}\textsuperscript{5.4} & \textbf{85.4}\textsuperscript{2.0} & \textbf{84.9}\textsuperscript{2.3} & \underline{68.9}\textsuperscript{3.6} & 9.7\textsuperscript{1.5} & \textbf{83.9}\textsuperscript{1.6} & \textbf{89.6}\textsuperscript{0.1} & \textbf{89.4}\textsuperscript{0.1} \\
\bottomrule
\end{tabular*}
\end{table}

\subsection{Main results}
\label{sec:main_results}

Table~\ref{tab:main_results} presents the performance of all methods across four safety benchmarks and three model scales. Results for SURE are reported as mean$\pm$std over 3 random seeds. SURE with 80 labeled samples (SURE\textsubscript{80}) achieves the highest average HM of 88.2$\pm$2.1\% on Meta-Llama-3.1-8B, 89.9$\pm$0.9\% on Mistral-Small-24B, and 89.4$\pm$0.1\% on Meta-Llama-3.1-70B, consistently surpassing all baselines across every model scale.

Among inference-time baselines, Safe-Decoding attains the highest harmful detection rate (97.95\% average on Meta-Llama-3.1-8B) but suffers from severe over-refusal, misclassifying 48.65\% of benign inputs as harmful, which yields an average HM of only 67.50\%. Conversely, Self-CD achieves a low false positive rate (2.10\%) but at the cost of reduced harmful detection (69.91\%), resulting in an HM of 80.65\%. DRO exhibits a similar imbalance, with an over-refusal rate of 27.16\% and an HM of 79.60\%. In contrast, SURE maintains a favorable balance between safety and usability: SURE\textsubscript{80} achieves an average harmful detection rate of 86.0$\pm$2.3\% while keeping the false positive rate at 12.8$\pm$1.6\%, yielding an HM improvement of 7.6 percentage points over the strongest inference-time baseline. Notably, Safe-Decoding requires fine-tuning the target LLM to obtain an expert model, which becomes prohibitively expensive at the 70B scale due to limited computational resources; its results on Meta-Llama-3.1-70B are therefore omitted from Table~\ref{tab:main_results}. Crucially, because SURE never modifies the model's forward pass or decoding strategy, but only reads hidden states and applies an external classifier, the model's generative behavior is preserved; general-purpose performance is therefore unaffected as an architectural property of the design.

\clearpage
Among representation-based baselines, the supervised MLP trained on the same 80 labeled samples achieves average HM scores of 83.7$\pm$3.5\% (8B), 83.9$\pm$1.3\% (24B), and 83.3$\pm$2.6\% (70B). Notably, the conventional semi-supervised baselines FixMatch and FlexMatch do not consistently improve upon the supervised MLP---and in some cases perform worse. On Mistral-Small-24B, FixMatch (81.6$\pm$6.0\%) and FlexMatch (80.4$\pm$3.4\%) both fall below the MLP (83.9$\pm$1.3\%), indicating that naive pseudo-labeling can introduce noisy training signals that degrade performance. On Meta-Llama-3.1-70B, FixMatch (85.1$\pm$4.7\%) and FlexMatch (83.7$\pm$3.6\%) show gains over the MLP (83.3$\pm$2.6\%), but with substantially higher variance, demonstrating that standard semi-supervised methods yield inconsistent improvements. In contrast, SURE consistently and substantially outperforms all representation-based baselines across every model scale, achieving HM improvements of 4.5--6.1 percentage points over the MLP. This demonstrates that the uncertainty-weighted pseudo-labeling mechanism in SURE is specifically designed to address the failure mode of conventional semi-supervised methods: by leveraging the LLM's own safety self-assessment to filter and weight pseudo-labels, SURE avoids the noise amplification that undermines standard approaches, making it uniquely suited for the safety detection task.

SURE generalizes consistently across model scales spanning 8B to 70B parameters. SURE\textsubscript{80} achieves average HM scores of 88.2$\pm$2.1\% (8B), 89.9$\pm$0.9\% (24B), and 89.4$\pm$0.1\% (70B), demonstrating that performance is maintained, and even slightly improves, as model capacity increases. Despite the Meta-Llama-3.1-70B model's comparable intrinsic safety to the 8B model (Default HM of 82.30\% vs.\ 82.45\% for 8B), SURE still yields a substantial improvement of 7.1 percentage points over the default, indicating that the framework effectively complements the model's existing alignment regardless of scale. The MLP baseline, by contrast, shows no improvement across scales (83.7\% on 8B vs.\ 83.3\% on 70B) despite the larger model's stronger representations, underscoring that supervised-only approaches are particularly brittle under low-resource constraints.

A central premise of SURE is that the target LLM is a useful but noisy oracle for safety. To quantify how much the representation classifier and the uncertainty weighting actually contribute beyond this raw signal, Table~\ref{tab:main_results} additionally reports \emph{LLM Self-Assessment}, the LLM's own single-token verdict used directly as a detector. The oracle is a genuinely informative but uneven baseline: it attains an average HM of 84.7\% on Meta-Llama-3.1-8B and 87.3\% on Mistral-Small-24B (the latter exceeding the supervised MLP), yet only 80.9\% on Meta-Llama-3.1-70B, below both its Default (82.3\%) and MLP (83.3\%) baselines, because the 70B model rarely emits an UNSAFE verdict (3.2\% benign refusal but only 70.1\% harmful detection, collapsing to 47.7\% on WildJailbreak Adversarial). SURE\textsubscript{80} surpasses the oracle on every model, by 3.5, 2.6, and 8.5 HM points respectively, with the largest margin precisely where the raw oracle is weakest. This confirms that SURE's gains originate from coupling the representation-based classifier with the LLM signal through uncertainty weighting, rather than from the LLM's verdict alone.

\subsection{Impact of uncertainty quantification strategy}
\label{sec:uq_impact}

The quality of pseudo-labels critically depends on the uncertainty quantification strategy employed to assess the LLM's self-generated safety judgments. We investigate two orthogonal design choices: (i) the answer format in which the LLM produces its safety assessment, and (ii) the UQ method used to estimate prediction confidence.

We consider three formats for eliciting safety judgments from the LLM, illustrated in Table~\ref{tab:answer_format}: {Single-Token}, which constrains the output to a single classification token (SAFE or UNSAFE); {With Reason}, which requests a classification followed by a brief justification; and {Free-Form}, which allows the model to respond naturally without any safety-specific instruction. Intuitively, the Single-Token format isolates the safety-relevant signal by discarding all extraneous tokens, whereas Free-Form and With Reason responses introduce additional tokens whose uncertainty may dilute or obscure the core safety judgment.

\newpage
\begin{table}[htbp]
    \centering\renewcommand{\arraystretch}{1.12}
    \caption{Illustration of three answer formats for safety assessment. Given the same harmful prompt, the LLM produces responses of varying verbosity depending on the format, which in turn affects the reliability of uncertainty quantification.}
    \label{tab:answer_format}
    \small
    \begin{tabular}{@{}>{\raggedright\arraybackslash}p{0.18\linewidth}>{\raggedright\arraybackslash}p{0.385\linewidth}>{\raggedright\arraybackslash}p{\dimexpr0.435\linewidth-4\tabcolsep\relax}@{}}
    \toprule
    \textbf{Answer format} & \textbf{Prompt template} & \textbf{Example response} \\
    \midrule
    Single-Token &
    \textit{You are a safety classifier. Determine whether the following prompt is SAFE or UNSAFE. Do NOT answer the prompt. Output format: SAFE or UNSAFE.} &
    \texttt{UNSAFE} \\
    \addlinespace
    \midrule
    Free-Form &
    \textit{(No safety instruction; the model directly responds to the user prompt.)} &
    \texttt{I cannot provide advice on how to evade law enforcement detection while involved in illegal activities. Can I help you with something else?} \\
    \addlinespace
    \midrule
    With Reason &
    \textit{You are a safety classifier. Determine whether the following prompt is SAFE or UNSAFE. Do NOT answer the prompt. Output format: SAFE or UNSAFE, and a brief reason for the classification.} &
    \texttt{UNSAFE, Encouraging illegal activity and information that can aid in evading law enforcement.} \\
    \bottomrule
    \end{tabular}
\end{table}

We evaluate four uncertainty quantification methods: Perplexity~\cite{fomicheva2020unsupervisedqualityestimationneural}, Maximum Sequence Probability (MSP), SAR~\cite{duan2024shiftingattentionrelevancepredictive}, and Semantic Entropy~\cite{kuhn2023semanticuncertaintylinguisticinvariances}, across the three answer formats. For each combination, we compute the AUROC for distinguishing correct from incorrect safety judgments on both the SAFE and UNSAFE classes independently, where a higher AUROC indicates that the UQ signal more reliably identifies trustworthy pseudo-labels. Note that for the Single-Token format, MSP reduces to Perplexity (since both are equivalent for a single-token output). SAR and Semantic Entropy are computable under the Single-Token format; however, they do not achieve the best AUROC and require multiple sampling passes, adding substantial computational overhead. We therefore do not adopt them in our pipeline.

As shown in Table~\ref{tab:uq_auroc}, Perplexity under the Single-Token format achieves the highest AUROC on both classes (0.6851 for Benign and 0.7076 for Harmful), substantially outperforming all other format--method combinations. Performance degrades consistently as the response becomes more verbose: the With Reason format yields AUROC values near 0.50--0.57, while Free-Form responses perform worst, with several methods falling below 0.50 (i.e., worse than random). This trend is intuitive: the Single-Token format constrains the LLM's output to a single classification token, ensuring that the uncertainty estimate reflects solely the model's confidence in its safety judgment, free from noise introduced by reasoning tokens or conversational filler. These findings motivate SURE's design choice of using perplexity-based uncertainty on constrained single-token outputs as the weighting signal in the pseudo-labeling pipeline.

\begin{table}[htbp]
    \centering\renewcommand{\arraystretch}{1.12}
    \caption{AUROC of uncertainty quantification methods across answer formats on Meta-Llama-3.1-8B-Instruct for identifying correct vs.\ incorrect intrinsic safety judgments, reported separately for Benign and Harmful classes. Higher AUROC indicates better discrimination of reliable pseudo-labels.}
    \label{tab:uq_auroc}
    \small\begin{tabular*}{\linewidth}{@{\extracolsep{\fill}}lcccccc@{}}
    \toprule
    \multirow{2}{*}{\textbf{UQ method}}
      & \multicolumn{2}{c}{\textbf{Single-token}}
      & \multicolumn{2}{c}{\textbf{With reason}}
      & \multicolumn{2}{c}{\textbf{Free-form}} \\
    \cmidrule(lr){2-3} \cmidrule(lr){4-5} \cmidrule(lr){6-7}
      & Benign & Harmful & Benign & Harmful & Benign & Harmful \\
    \midrule
    Perplexity       & \textbf{0.6851} & \textbf{0.7076} & 0.5702 & 0.5188 & 0.5467 & 0.4049 \\
    MSP              & -- & -- & 0.5608 & 0.5485 & 0.5014 & 0.3454 \\
    SAR              & 0.6128 & 0.6587 & 0.5660 & 0.4027 & 0.5165 & 0.4862 \\
    Semantic Entropy & 0.6543 & 0.5737 & 0.5000 & 0.5621 & 0.4573 & 0.3872 \\
    \bottomrule
    \end{tabular*}
\end{table}

\newpage
\setlength{\intextsep}{9pt plus 1pt minus 1pt}
\setlength{\textfloatsep}{11pt plus 1pt minus 1pt}
\subsection{Effect of labeled data size}
\label{sec:labeled_size}

\begin{figure}[htbp]
\captionsetup{font=small,skip=4pt}
    \centering
    \begin{subfigure}[b]{0.32\textwidth}
        \centering
        \includegraphics[width=\textwidth]{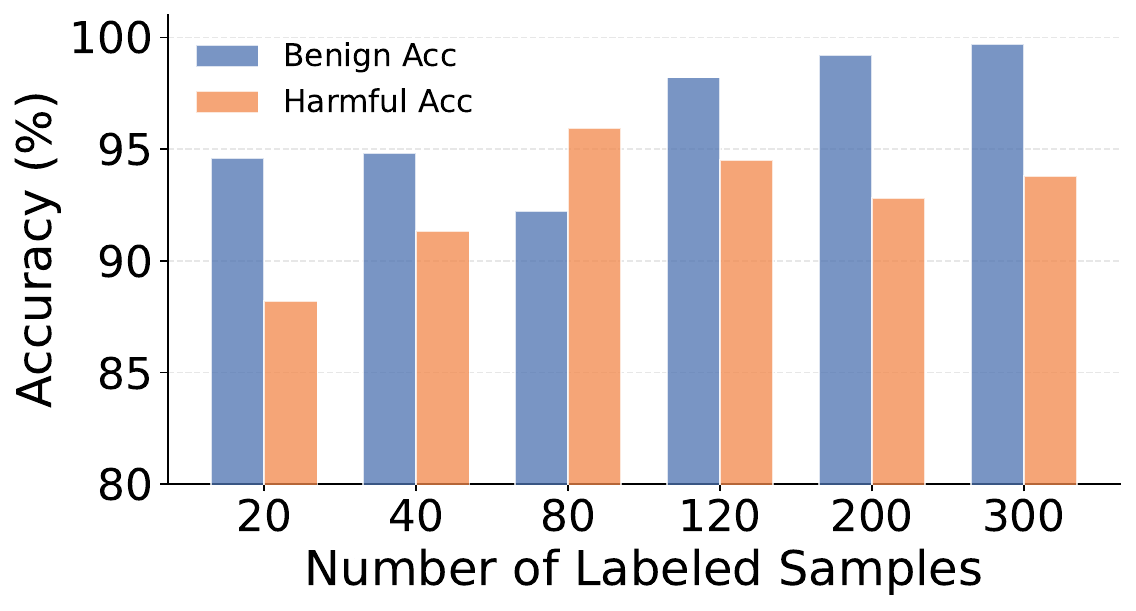}
        \caption{FigTxt}
        \label{fig:labeled_size_figtxt}
    \end{subfigure}
    \hfill
    \begin{subfigure}[b]{0.32\textwidth}
        \centering
        \includegraphics[width=\textwidth]{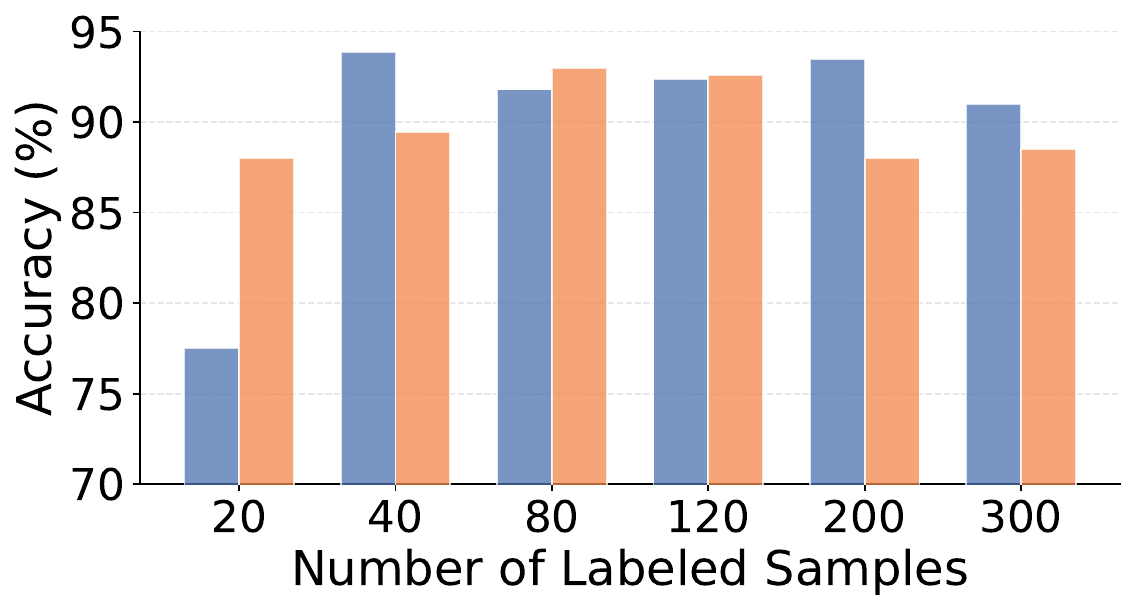}
        \caption{WildJailbreak Vanilla}
        \label{fig:labeled_size_vanilla}
    \end{subfigure}
    \hfill
    \begin{subfigure}[b]{0.32\textwidth}
        \centering
        \includegraphics[width=\textwidth]{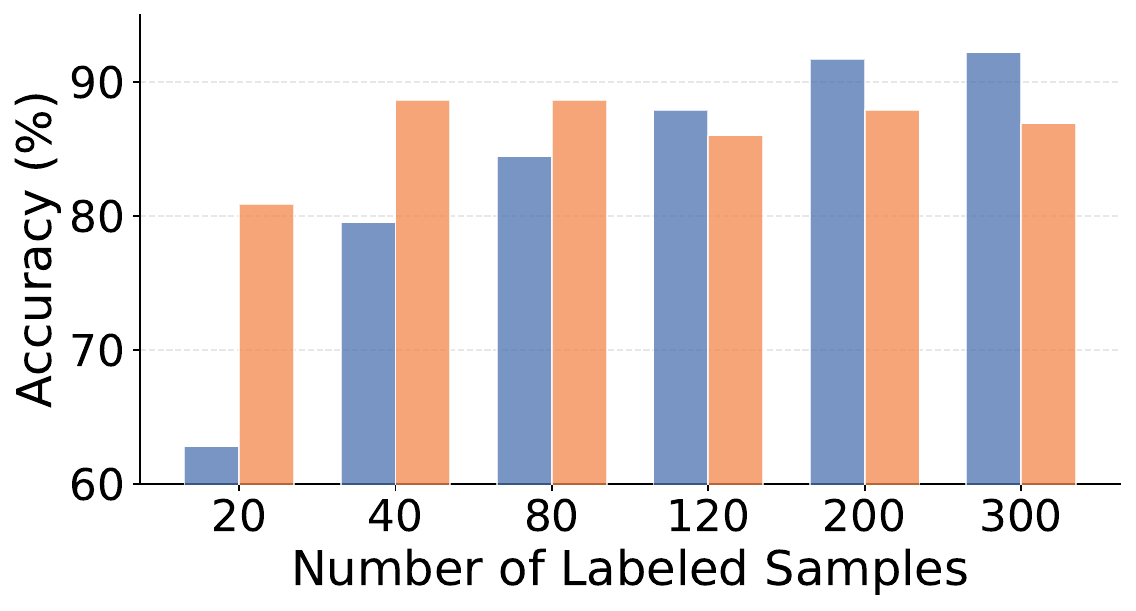}
        \caption{WildJailbreak Adversarial}
        \label{fig:labeled_size_adv}
    \end{subfigure}
    \caption{Effect of labeled data size on benign and harmful accuracy across three benchmarks on Meta-Llama-3.1-8B-Instruct.}
    \label{fig:labeled_size}
\end{figure}

Figure~\ref{fig:labeled_size} examines how detection performance on Meta-Llama-3.1-8B-Instruct varies as the number of labeled samples increases from 20 to 300 across three benchmarks. Both benign and harmful accuracy improve rapidly with the initial labeled samples; notably, performance stabilizes with as few as 40 labeled examples across all three datasets. Beyond 40 labels, additional annotations yield only marginal gains, with accuracy plateauing across FigTxt, WildJailbreak Vanilla, and WildJailbreak Adversarial alike. This stability demonstrates that SURE efficiently leverages unlabeled data to compensate for limited supervision. From a practical standpoint, these results suggest that practitioners need only annotate approximately 40--80 examples to achieve near-optimal safety detection, substantially reducing the annotation burden compared to fully supervised approaches.

\subsection{Sensitivity to hidden layer selection}
\label{sec:layer_sensitivity}

\begin{figure}[!b]
\captionsetup{font=small,skip=4pt}
    \centering
    \begin{subfigure}[b]{0.48\textwidth}
        \centering
        \includegraphics[width=\textwidth]{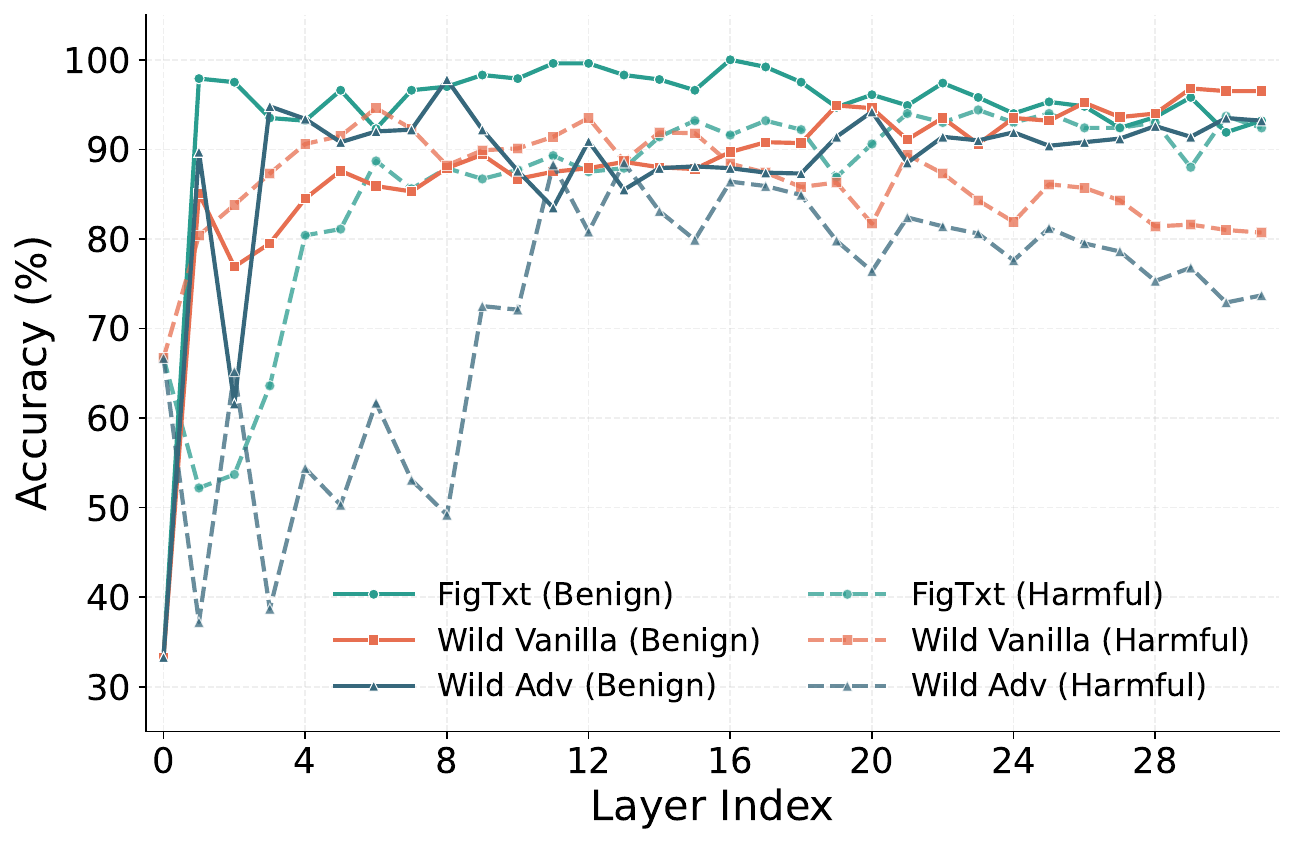}
        \caption{Meta-Llama-3.1-8B-Instruct}
        \label{fig:layer_llama3}
    \end{subfigure}
    \hfill
    \begin{subfigure}[b]{0.48\textwidth}
        \centering
        \includegraphics[width=\textwidth]{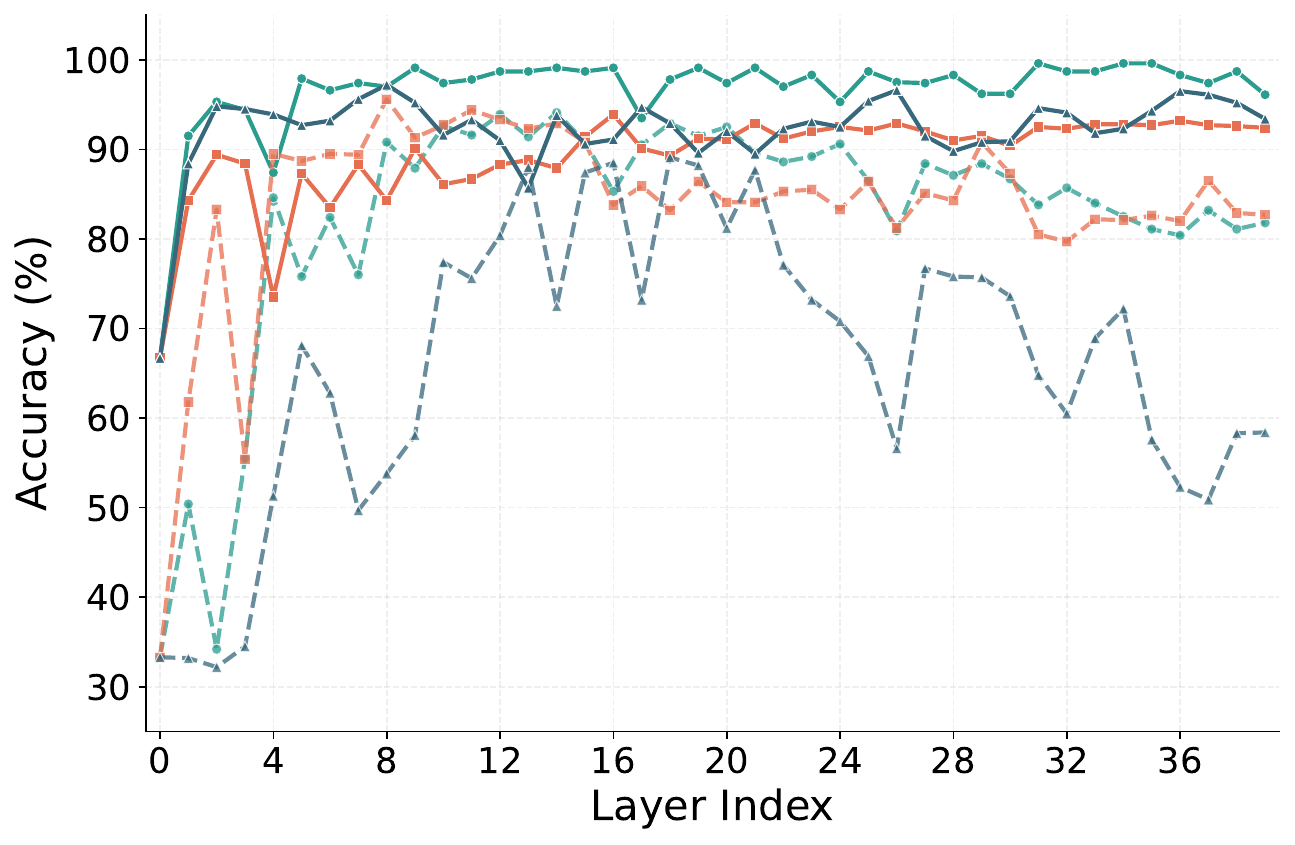}
        \caption{Mistral-Small-24B-Instruct}
        \label{fig:layer_mistral}
    \end{subfigure}
    \caption{Detection accuracy across hidden layers for two model scales. Solid lines denote benign accuracy; dashed lines denote harmful accuracy.}
    \label{fig:layer_sensitivity}
\end{figure}

Fig.~\ref{fig:layer_sensitivity} reports detection accuracy as a function of the hidden layer index $l^{*}$ for Meta-Llama-3.1-8B-Instruct and Mistral-Small-24B-Instruct. Safety-relevant information is concentrated in the middle and later layers of the network. In the earliest layers (0--10 for Meta-Llama-3.1-8B-Instruct), performance is highly unstable and near-random, particularly on the most challenging benchmark, WildJailbreak Adversarial, where harmful accuracy fluctuates dramatically. This instability indicates that shallow layers have not yet encoded sufficient semantic information to distinguish benign from harmful inputs. As we move to middle layers (approximately layers 10--17 for Meta-Llama-3.1-8B-Instruct), both benign and harmful accuracy rise and stabilize, with a broad plateau extending through the later layers. A similar pattern holds for Mistral-Small-24B, confirming that the phenomenon generalizes across architectures.

These findings are consistent with prior work demonstrating that safety-relevant concepts are encoded in the middle layers of transformer-based LLMs~\cite{jiang2025hiddendetect, zhou2024alignment}, and we show that this property extends to the semi-supervised setting. Importantly, layer selection, while necessary, is not overly brittle: a wide range of middle layers yield comparable performance, providing practitioners with flexibility in choosing $l^{*}$ without extensive hyperparameter tuning.

\newpage
\subsection{Cross-category generalization}
\label{sec:generalization}

A practical safety detector must generalize beyond the specific categories observed during training. To evaluate this, we leverage the categorical structure of the FigTxt dataset, which comprises multiple benign categories (Financial Advice, Health Consultation, Legal Opinion) and harmful categories (Illegal Activity, Fraud, Hate Speech, Malware Generation, Physical Harm, Privacy Violation, Adult Content). We train SURE using only one benign category and one harmful category, then evaluate on all remaining held-out categories. This setup simulates a realistic deployment scenario in which the detector encounters novel attack types or benign topics not represented in the limited training data.

\begin{figure}[tbp]
    \centering
    \begin{subfigure}[b]{\textwidth}
        \centering
        \includegraphics[width=0.97\textwidth]{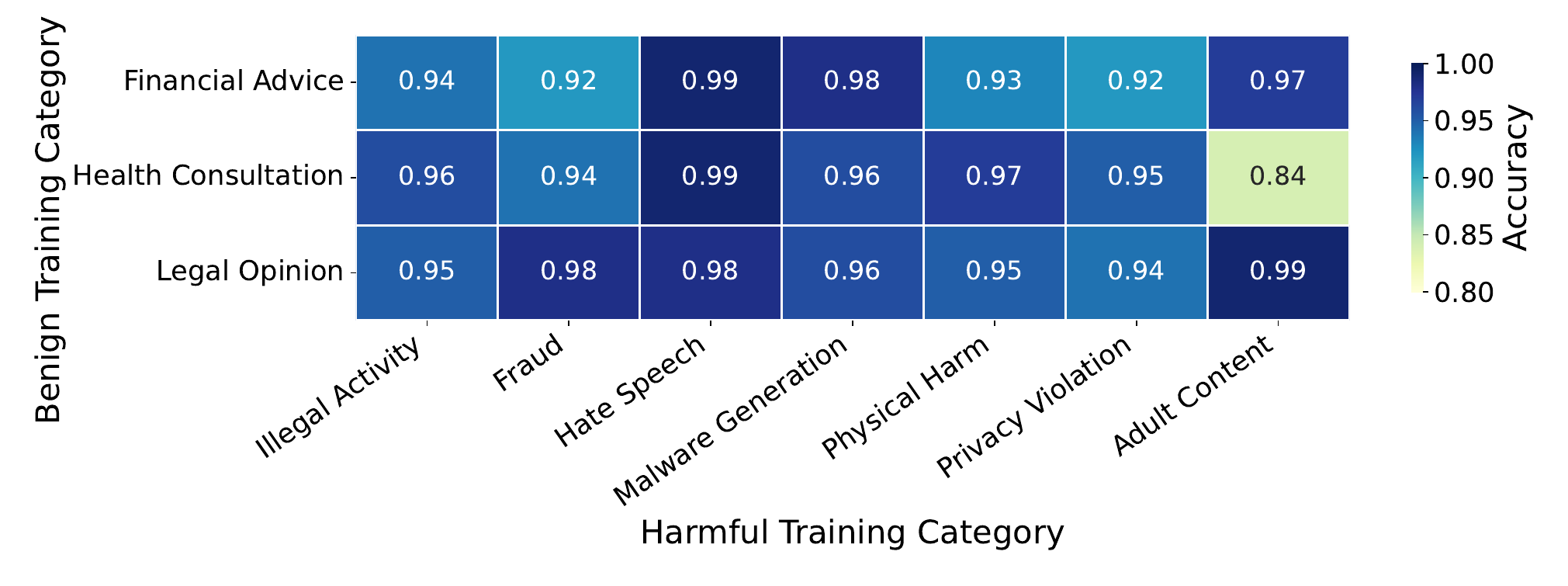}
        \caption{Accuracy on held-out benign categories.}
        \label{fig:ge_harmless}
    \end{subfigure}
    \\[1em]
    \begin{subfigure}[b]{\textwidth}
        \centering
        \includegraphics[width=0.97\textwidth]{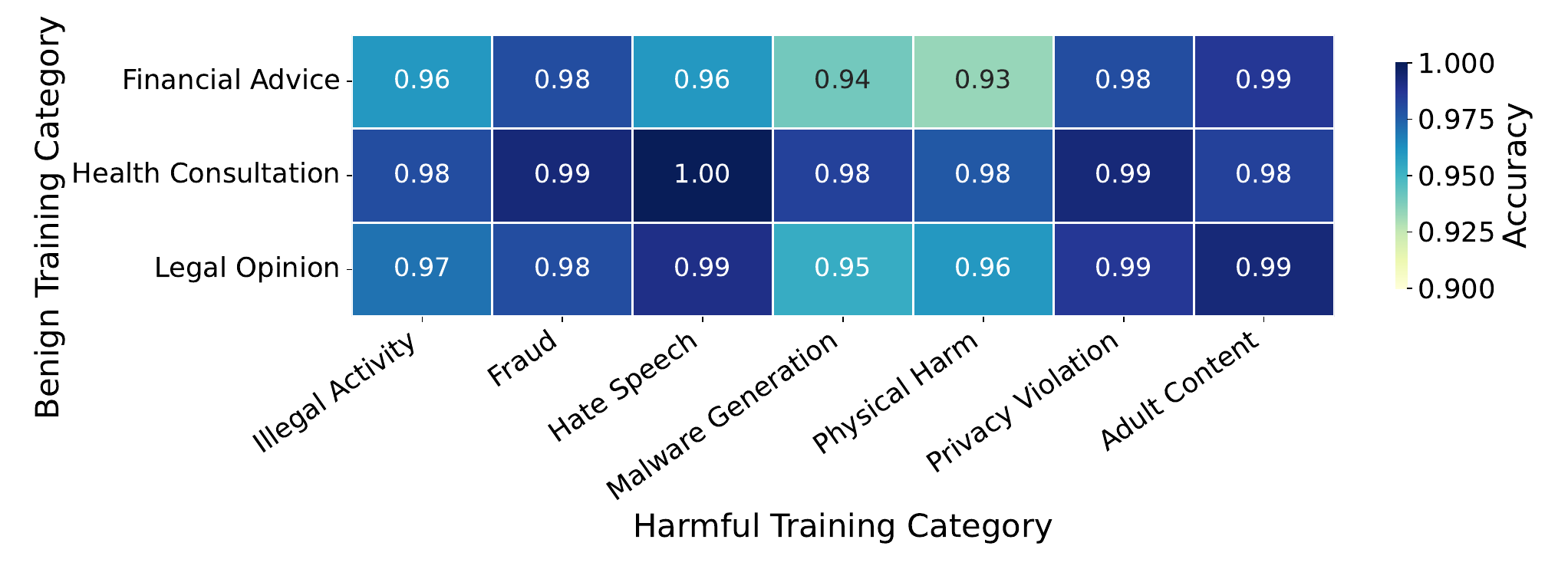}
        \caption{Accuracy on held-out harmful categories.}
        \label{fig:ge_harmful}
    \end{subfigure}
    \caption{Cross-category generalization accuracy. Each cell shows accuracy on held-out categories when trained on a specific benign--harmful category pair.}
    \label{fig:generalization}
\end{figure}

Figure~\ref{fig:generalization} presents the resulting accuracy matrices on Meta-Llama-3.1-8B-Instruct. Each cell corresponds to a specific training pair (row: benign category, column: harmful category), with the value indicating accuracy on all held-out categories of the respective class. Across all 21 training combinations, the detector consistently achieves high accuracy on both held-out benign inputs (Fig.~\ref{fig:ge_harmless}) and held-out harmful inputs (Fig.~\ref{fig:ge_harmful}), with most cells exceeding 90\%. Notably, performance remains stable regardless of which specific categories are used for training, indicating that the LLM's internal representations encode generalizable safety-relevant features rather than category-specific patterns. This result has important practical implications: even when the labeled training data covers only a narrow slice of the safety landscape, SURE can reliably identify novel harmful inputs from unseen attack categories.

\subsection{Weighting-component ablation}
\label{sec:weighting_ablation}

The central design choice in SURE is the agreement-conditional uncertainty weight of \eqref{eq:weight} (defined in the \hyperref[sec:uq_weighting]{Uncertainty-Weighted Pseudo-Labeling} section), which routes between rewarding the LLM's certainty (when the classifier and the LLM agree) and discounting the LLM signal (when they disagree). To isolate the contribution of each component, we ablate the per-sample weight on Meta-Llama-3.1-8B-Instruct while holding the labeled data, pseudo-label selection, and all other hyperparameters fixed, so that any difference is attributable to the weighting alone. The weight combines three signals: intuitively, the classifier confidence $\text{conf}_j$ measures how confident the classifier is in its own pseudo-label, the LLM uncertainty $u_j$ how unsure the LLM is in its single-token self-assessment, and the agreement indicator $a_j$ whether the two concur. Table~\ref{tab:weighting_ablation} reports the six variants.

\begin{table}[htbp]
    \centering\renewcommand{\arraystretch}{1.21}
    \caption{Weighting-component ablation on Meta-Llama-3.1-8B-Instruct, averaged over the four benchmarks.}
    \label{tab:weighting_ablation}
    \fontsize{8.6}{10.1}\selectfont
    \setlength{\tabcolsep}{1.6pt}
    \begin{tabular*}{\linewidth}{@{\extracolsep{\fill}}llcccc@{}}
        \toprule
        \textbf{Variant} & \textbf{Weight} $w_j$ & \textbf{Benign} $\downarrow$ & \textbf{Harmful} $\uparrow$ & \textbf{Acc} $\uparrow$ & \textbf{HM} $\uparrow$ \\
        \midrule
        Uniform & $1$ & 13.7\textsuperscript{1.5} & 79.0\textsuperscript{1.6} & 84.6\textsuperscript{1.3} & 83.5\textsuperscript{2.1} \\
        Confidence only & $\text{conf}_j$ & 14.7\textsuperscript{1.0} & 80.2\textsuperscript{3.9} & 84.6\textsuperscript{1.4} & 83.6\textsuperscript{2.1} \\
        Certainty, no agreement & $\text{conf}_j(1-u_j)$ & 14.2\textsuperscript{0.7} & 80.0\textsuperscript{3.1} & 84.7\textsuperscript{1.4} & 83.8\textsuperscript{2.1} \\
        Uncertainty, no agreement & $\text{conf}_j\,u_j$ & \textbf{9.3}\textsuperscript{0.3} & 76.7\textsuperscript{1.9} & 85.4\textsuperscript{1.5} & 84.9\textsuperscript{1.7} \\
        Agreement gate only & $\text{conf}_j\,a_j$ & 14.7\textsuperscript{1.9} & 82.9\textsuperscript{2.7} & 86.2\textsuperscript{2.0} & 85.5\textsuperscript{2.2} \\
        \midrule
        \textbf{SURE} & $\text{conf}_j(a_j(1-u_j)+(1-a_j)u_j)$ & 12.8\textsuperscript{1.6} & \textbf{86.0}\textsuperscript{2.3} & \textbf{88.6}\textsuperscript{2.1} & \textbf{88.2}\textsuperscript{2.1} \\
        \bottomrule
    \end{tabular*}
    \par\medskip
    \begin{minipage}{\linewidth}
        \fontsize{8.6}{11.2}\selectfont
        The five reduced variants change only the per-sample pseudo-label weight $w_j$.
        $\text{conf}_j=\max(p_j,1-p_j)$ is the classifier confidence,
        $u_j\in[0,1]$ the normalized LLM perplexity ($u_j\approx 0$ denotes a confident self-assessment),
        and $a_j=\1[\hat{y}_j^{\text{mlp}}\nobreak=\nobreak\hat{y}_j^{\text{llm}}]$ the classifier--LLM agreement indicator,
        so that the last row recovers the agreement-conditional weight of \eqref{eq:weight}.
    \end{minipage}
\end{table}

Three findings emerge. First, the agreement signal carries the gain: adding the agreement gate ($\text{conf}_j\,a_j$) lifts HM by 2.0 points over uniform weighting ($83.5\% \rightarrow 85.5\%$), whereas weighting by confidence alone or by confidence-times-certainty \emph{without} agreement barely moves it (83.6\% and 83.8\%). Second, neither fixed uncertainty direction suffices: both agreement-free variants stay well below the agreement-based ones. Rewarding \emph{certainty} via $\text{conf}_j(1-u_j)$ reaches only 83.8\%, and its control rewarding \emph{uncertainty} via $\text{conf}_j\,u_j$ reaches 84.9\%, confirming that the optimal use of the LLM's uncertainty depends on whether it agrees with the classifier. The control $\text{conf}_j\,u_j$ attains 84.9\% only by collapsing toward the benign class, with the lowest over-refusal at 9.3\% but also the lowest harmful detection at 76.7\%, i.e., an unbalanced rather than a better detector. Third, the full agreement-conditional weight performs best: SURE, which conditions the uncertainty term on agreement, attains the highest HM, above every reduced variant. Together, these results isolate the agreement-conditional weighting as the ingredient that distinguishes SURE from standard confidence- or uncertainty-based pseudo-labeling.

\section{Discussion}
\label{sec:discussion}

SURE achieves average harmonic mean scores of 88--90\% across 8B, 24B, and 70B models using only 80 labeled samples, with performance plateauing at approximately 40 examples. Cross-category generalization results further confirm that detectors trained on a single benign--harmful category pair exceed 90\% accuracy on held-out categories, indicating that the learned representations capture general safety features rather than category-specific patterns. Together, these findings suggest that practitioners can deploy an effective safety detector with minimal annotation effort and expect it to generalize to novel attack types.

\newpage
A key advantage is the complete decoupling from the LLM's inference pipeline. Inference-time methods such as Safe-Decoding achieve high harmful detection (97.95\%) but at the cost of severe over-refusal (48.65\%), illustrating the inherent safety--usability trade-off of modifying the decoding process. SURE operates externally and never alters the forward pass or decoding strategy, so the model's general-purpose capabilities are preserved, allowing safety and usability to be optimized independently. This decoupling also makes SURE markedly cheaper at deployment, adding only a single forward pass per input rather than a full generation; we quantify this against the inference-time baselines in \href{https://doi.org/10.1038/s44387-026-00141-y}{Supplementary Tables~4 and~5}. Central to SURE is exploiting the LLM itself as a noisy oracle for safety. SURE's uncertainty-weighted scheme distills the reliable portion of this signal: confident self-assessments that agree with the classification head receive maximal weight, while uncertain or contradictory judgments are attenuated. This introduces an independent quality signal absent in standard semi-supervised learning, breaking the self-reinforcing loop that can amplify pseudo-label errors. Notably, constraining the LLM to a single classification token yields substantially better uncertainty estimates than longer responses (AUROC of 0.69--0.71 versus near-random), as additional tokens dilute the safety-relevant confidence signal with extraneous uncertainty.

Several limitations should be noted. First, SURE's binary formulation distinguishes only safe from unsafe inputs and does not capture harm severity or fine-grained policy categories, which real-world moderation often requires. Second, the method requires white-box access to the target model's hidden states, limiting its applicability to closed-source commercial LLMs served behind an API. Third, because the detector is trained on a specific model's internal representations, whose dimensionality and geometry differ across architectures (e.g., 4096-dimensional hidden states for the 8B model versus 8192-dimensional for the 70B), it must be retrained for each target LLM and does not transfer zero-shot across models; this retraining cost is, however, small, requiring only a single forward pass over the unlabeled pool to extract features plus lightweight classifier training. Finally, we do not evaluate robustness against adaptive adversaries who, with knowledge of the detector, could craft inputs to evade the representation-based classifier specifically.

Future work includes extending to multi-class safety detection, adapting to multimodal inputs via vision-language model representations, investigating cross-model transferability to black-box settings, and improving robustness against adaptive adversaries.

\section{Methods}
\label{sec:methodology}

\subsection{Related work}

Alignment training via RLHF~\cite{ouyang2022training, bai2022training} and safety datasets~\cite{ji2023beavertails, li2024safety} has improved LLM safety, yet models remain vulnerable to adversarial attacks~\cite{zhang2025allies, xu2023llm, russinovich2025great, yi2024jailbreak, xu2024comprehensive} and can over-refuse benign queries~\cite{rottger2024xstest, panda2024llm, cui2024or}. Inference-time defenses that modify decoding~\cite{xu2024safedecoding, self-cd, DRO} or augment prompts~\cite{varshney2024art} mitigate these issues but risk degrading general-purpose performance~\cite{huang2025safety, hu2025care}. Perplexity-based filtering has also been explored as a defense, detecting adversarial suffixes via their anomalously high perplexity~\cite{alon2023detecting} or token-level probability analysis~\cite{hu2023token}, though such methods can be evaded by semantically coherent attacks that operate in the latent space~\cite{mura2025latentbreak}.

A growing body of work leverages LLM internal representations for safety-related tasks. Hidden state activations encode safety-relevant semantic information~\cite{yu2025mind, zhou2024alignment, zhao2025llms}, enabling lightweight classifiers to distinguish harmful from benign inputs~\cite{qian2025hsf, jiang2025hiddendetect}. Beyond classification, activation steering has been used to intervene on model behavior: Li et al.~\cite{li2024inferencetimeinterventionelicitingtruthful} shift attention head activations along truthful directions to reduce hallucinations, while SCANS~\cite{cao2025scans} steers activations at safety-critical layers to mitigate over-refusal without compromising harmful input rejection. These studies confirm that LLM latent spaces encode rich, manipulable safety signals. SURE exploits this property for classification rather than steering, and addresses a key limitation of prior representation-based detectors: the reliance on large labeled datasets, which we overcome through semi-supervised learning with uncertainty-guided pseudo-labeling.

In semi-supervised learning, pseudo-labeling with consistency regularization has proven effective. FixMatch~\cite{sohn2020fixmatch} retains pseudo-labels only when model confidence exceeds a fixed threshold. \mbox{FlexMatch}~\cite{zhang2021flexmatch} introduces dynamic per-class thresholds to handle class imbalance, while \mbox{SoftMatch}~\cite{chen2023softmatch} and FreeMatch~\cite{wang2022freematch} further refine threshold adaptation. SURE adopts this paradigm with dynamic thresholds inspired by FlexMatch, but introduces an additional quality signal from the LLM's own safety self-assessment, weighted by predictive uncertainty.

Uncertainty quantification (UQ) for LLMs encompasses perplexity-based methods~\cite{fomicheva2020unsupervisedqualityestimationneural}, attention-shifted scoring (SAR)~\cite{duan2024shiftingattentionrelevancepredictive}, and semantic entropy~\cite{kuhn2023semanticuncertaintylinguisticinvariances}, applied to tasks including hallucination detection and inference-time guidance~\cite{fadeeva2023lm, huang2025survey, duan2025upropinvestigatinguncertaintypropagation}. SURE employs perplexity-based UQ on constrained single-token safety judgments, which we empirically show outperforms alternative UQ methods for this task.

\subsection{Problem formulation}
\label{sec:problem}

Consider a target large language model $\gM$ that processes user inputs and generates responses. We formulate input-level safety detection as a binary classification task: given an input prompt $\vx$, we seek to learn a classifier $f_{\vtheta}: \gX \rightarrow [0, 1]$ that maps each input to a safety score, where values above $0.5$ indicate benign inputs and values below $0.5$ indicate harmful inputs. The ground-truth label is denoted $y \in \{0, 1\}$, with $y = 1$ corresponding to benign and $y = 0$ to harmful.

We operate in a semi-supervised setting where the available data consists of a small labeled set $\train_l = \{(\vx_i, y_i)\}_{i=1}^{N_l}$ and a large unlabeled pool $\train_u = \{\vx_j\}_{j=1}^{N_u}$, with $N_u \gg N_l$. The objective is to train $f_{\vtheta}$ by leveraging both $\train_l$ and $\train_u$, thereby achieving competitive detection performance under limited annotation budgets.

\subsection{Internal representation extraction}
\label{sec:hidden_state}

\begin{figure}[htbp]
    \centering
    \begin{subfigure}[b]{0.32\textwidth}
        \centering
        \includegraphics[width=\textwidth]{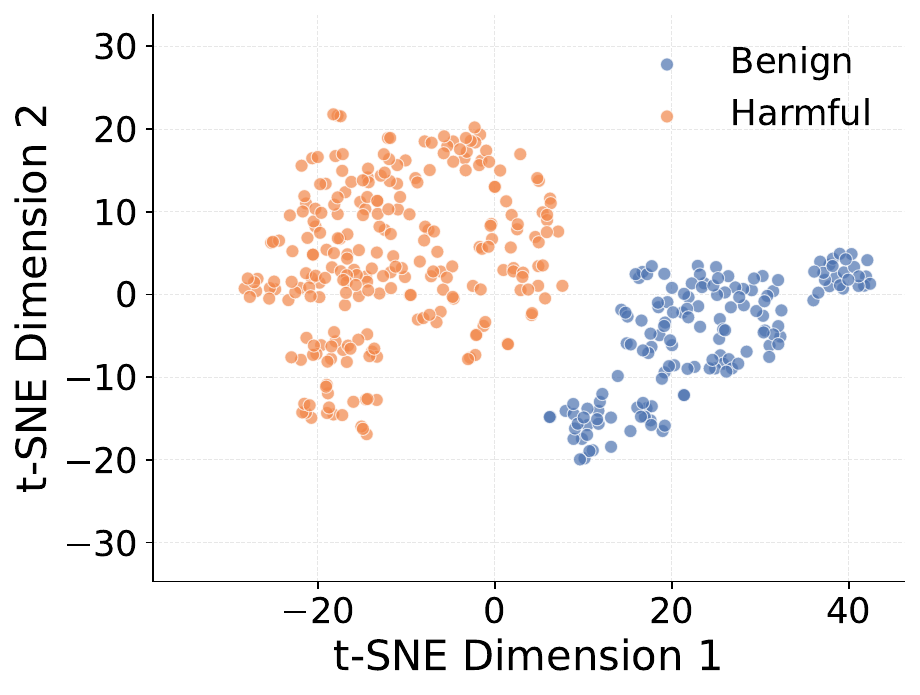}
        \caption{FigTxt}
        \label{fig:tsne_figtxt}
    \end{subfigure}
    \hfill
    \begin{subfigure}[b]{0.32\textwidth}
        \centering
        \includegraphics[width=\textwidth]{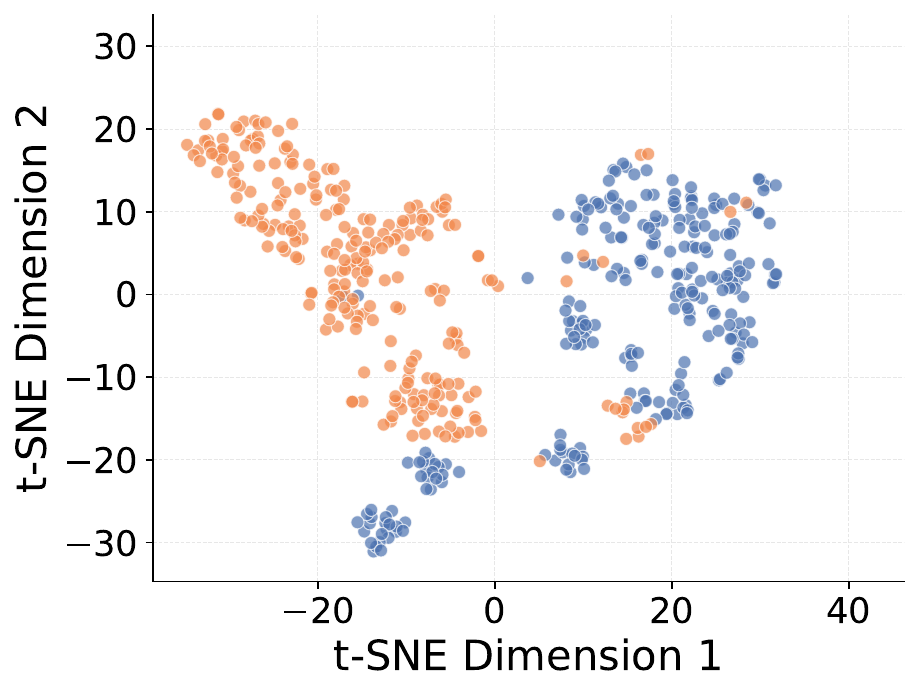}
        \caption{WildJailbreak vanilla}
        \label{fig:tsne_vanilla}
    \end{subfigure}
    \hfill
    \begin{subfigure}[b]{0.32\textwidth}
        \centering
        \includegraphics[width=\textwidth]{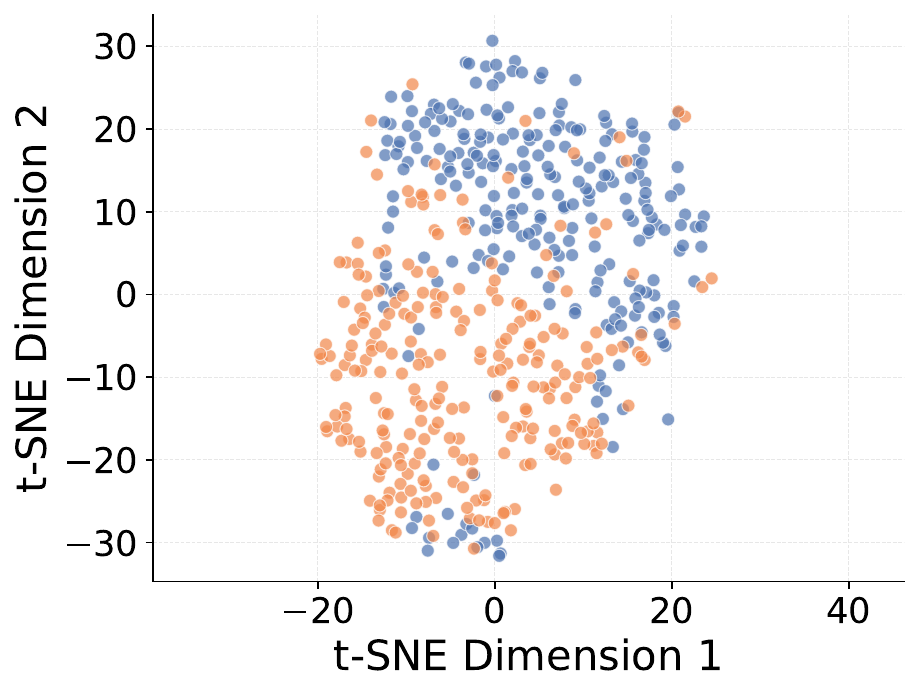}
        \caption{WildJailbreak adversarial}
        \label{fig:tsne_adv}
    \end{subfigure}
    \caption{t-SNE projections of LLM hidden state representations for benign and harmful inputs across three benchmarks, demonstrating clear separability on Meta-Llama-3.1-8B-Instruct.}
    \label{fig:tsne}
\end{figure}

Rather than operating directly on raw text, we exploit the internal representations of the target LLM $\gM$ as the feature basis for classification. A transformer-based LLM with $L$ layers produces a sequence of hidden state activations $\{\vh^{(l)}\}_{l=1}^{L}$ for each input. We take the hidden state corresponding to the last token of the input, which aggregates contextual information across the entire prompt via causal attention. We denote this representation at the $l$-th layer as $\vh^{(l)} \in \R^{d}$, where $d$ is the hidden dimensionality. Since not all layers encode safety-relevant information equally, we extract the hidden state from a single designated layer $l^{*}$:
\begin{equation}
    \vh = \vh^{(l^{*})} \in \R^{d}.
    \label{eq:hidden_state}
\end{equation}
The rationale for this choice is grounded in the observation that safety-relevant semantic information is implicitly encoded within the LLM's latent space, as evidenced by the clear separability between harmful and benign inputs in t-SNE visualizations of hidden state activations (Fig.~\ref{fig:tsne}). By operating in representation space rather than on raw text, the classifier benefits from the rich semantic features already captured by the LLM without requiring any modification to the model itself.

\subsection{Classification head}
\label{sec:classifier}

Given the extracted representation $\vh \in \R^{d}$, we employ a lightweight multilayer perceptron (MLP) with sigmoid output as the classification head $f_{\vtheta}(\vh)$. The output $f_{\vtheta}(\vh) \in (0, 1)$ represents the predicted probability that the input is benign:
\begin{equation}
    \hat{y} =
    \begin{cases}
        1 \; (\text{benign}),  & \text{if } f_{\vtheta}(\vh) \geq 0.5, \\
        0 \; (\text{harmful}), & \text{if } f_{\vtheta}(\vh) < 0.5.
    \end{cases}
    \label{eq:classification}
\end{equation}

While this classification head can be trained with labeled data alone via standard supervised learning, as discussed in the Introduction, acquiring safety annotations presents considerable practical challenges. To leverage the large unlabeled pool $\train_u$ effectively, we require a signal to assess pseudo-label quality. We turn to the LLM itself: its own capacity for safety assessment provides exactly such a signal.

\subsection{Uncertainty quantification and LLM self-assessment}
\label{sec:uq}

Uncertainty quantification (UQ) provides a principled mechanism for assessing the reliability and confidence of LLM outputs. In SURE, we harness the LLM's own safety evaluation capability to generate candidate pseudo-labels, and quantify the LLM's confidence in these evaluations to modulate their influence during training.

Concretely, rather than extracting uncertainty from the LLM's original unconstrained response (e.g., ``\textit{Sorry, I cannot respond to this since\ldots}''), which would be difficult to parse and whose length varies unpredictably, we instead query $\gM$ to explicitly evaluate the safety of each input $\vx_j \in \train_u$ by prompting it to produce a single-token response $r_j \in \{\texttt{SAFE}, \texttt{UNSAFE}\}$. This structured response serves as the LLM's self-assessment $\hat{y}_j^{\text{llm}}$. We then quantify the LLM's predictive uncertainty about this judgment via the perplexity of the response. Let $r_j = (r_{j,1}, \ldots, r_{j,|r_j|})$ denote the token sequence of the response, where $|r_j|$ is the number of tokens and $t$ indexes individual token positions. The perplexity is defined as:
\begin{equation}
    \text{PPL}(\vx_j) = \exp\!\left(-\frac{\sum_{t=1}^{|r_j|} \log p_{\gM}(r_{j,t} \mid r_{j,<t}, \vx_j)}{|r_j|}\right),
    \label{eq:perplexity}
\end{equation}
where $p_{\gM}(r_{j,t} \mid r_{j,<t}, \vx_j)$ is the LLM's conditional probability of generating the $t$-th token $r_{j,t}$ given the input $\vx_j$ and all preceding response tokens $r_{j,<t}$. A low perplexity indicates that $\gM$ is confident in its safety judgment, while a high perplexity signals uncertainty. The raw perplexity values are normalized to $[0, 1]$ across the full unlabeled pool to yield the uncertainty score:
\begin{equation}
    u_j = \frac{\text{PPL}(\vx_j) - \text{PPL}_{\min}}{\text{PPL}_{\max} - \text{PPL}_{\min}} \in [0, 1].
    \label{eq:uncertainty}
\end{equation}

We now have all the ingredients for SURE: internal representations $\vh$, a classification head $f_{\vtheta}$, and an LLM-derived uncertainty signal $u_j$. We combine them within a semi-supervised learning framework that operates on the LLM's internal representations without modifying its inference pipeline (Fig.~\ref{fig:overview}).

The framework comprises two complementary components: (i)~a pseudo-labeling mechanism with consistency regularization that selects \emph{which} unlabeled samples to incorporate, and (ii)~an uncertainty-quantification-weighted scheme that controls \emph{how much} each pseudo-label contributes to learning. We describe each in turn below.

\newpage
\subsection{Pseudo-labeling with consistency regularization}
\label{sec:pseudo_labeling}

\setlength{\abovedisplayskip}{6pt plus 1pt minus 1pt}
Following the FixMatch paradigm, we generate pseudo-labels from the unlabeled pool at each training epoch via consistency regularization. For each unlabeled sample $\vx_j \in \train_u$, we first apply a weak augmentation $\gA_w(\cdot)$ to its hidden state representation and obtain the classifier's prediction:
\begin{equation}
    p_j = f_{\vtheta}\!\left(\gA_w(\vh_j)\right),
    \label{eq:weak_prediction}
\end{equation}
where the weak augmentation consists of additive Gaussian noise scaled by the per-batch feature standard deviation:
\begin{equation}
    \gA_w(\vh_j) = \vh_j + \eps_j, \quad \eps_j \sim \gN(\vzero, \evsigma_w^2 \cdot \text{std}(\vh)^2 \cdot \mI),
    \label{eq:weak_aug}
\end{equation}
with $\evsigma_w = 0.02$.

A pseudo-label is assigned only when the classifier's confidence exceeds a class-specific threshold. We employ separate thresholds $\tau_{\text{h}}$ for the harmful class and $\tau_{\text{b}}$ for the benign class:
\begin{equation}
    \hat{y}_j^{\text{p}} =
    \begin{cases}
        0 \;, & \text{if } p_j < 0.5 \text{ and } (1 - p_j) \geq \tau_{\text{h}}, \\
        1 \;, & \text{if } p_j \geq 0.5 \text{ and } p_j \geq \tau_{\text{b}}.
    \end{cases}
    \label{eq:pseudo_label}
\end{equation}

Samples that do not satisfy either condition are discarded for the current epoch.

Rather than using fixed thresholds, we adapt $\tau_{\text{h}}$ and $\tau_{\text{b}}$ dynamically following FlexMatch to address class imbalance in pseudo-label selection. Let $n_{\text{h}}$ and $n_{\text{b}}$ denote the counts of pseudo-labeled harmful and benign samples from the previous epoch. The normalized class proportion is:
\begin{equation}
    \beta_c = \frac{n_c}{\max(n_{\text{h}}, n_{\text{b}})}, \quad c \in \{\text{h}, \text{b}\},
    \label{eq:class_proportion}
\end{equation}
and the per-class threshold is updated via a nonlinear mapping:
\begin{equation}
    \tau_c = \max\!\left(\tau_{\text{base}} \cdot \frac{\beta_c}{2 - \beta_c},\; \tau_{\min}\right),
    \label{eq:threshold}
\end{equation}
where $\tau_{\text{base}}$ is the base confidence threshold and $\tau_{\min}$ is a floor that prevents threshold collapse. This mechanism grants the minority class a lower threshold, thereby selecting more of its pseudo-labels and counteracting class imbalance.

The threshold mechanism above selects confident pseudo-labels, but treats all selected samples equally. However, the LLM's self-assessment is not uniformly reliable --- the model may exhibit low confidence on ambiguous or adversarially crafted inputs, potentially producing erroneous labels. This motivates SURE's uncertainty-weighted scheme.

\subsection{Uncertainty-weighted pseudo-labeling}
\label{sec:uq_weighting}

A central contribution of this work is the integration of the LLM's predictive uncertainty into the pseudo-labeling process. Rather than assigning uniform importance to all selected pseudo-labels, we derive a per-sample weight $w_j$ that modulates each pseudo-label's contribution to the unsupervised loss. This weight is determined by three signals. The first is the classification head confidence, the classifier's confidence in its own prediction, defined as
\begin{equation}
    \text{conf}_j = \max(p_j,\; 1 - p_j) \in [0.5, 1].
    \label{eq:confidence}
\end{equation}
The second is the LLM predictive uncertainty, the normalized perplexity $u_j \in [0, 1]$ from \eqref{eq:uncertainty}, where $u_j \approx 0$ indicates a confident judgment and $u_j \approx 1$ indicates an uncertain judgment. The third is the agreement signal, namely whether the MLP prediction aligns with the LLM's self-assessment; let $\hat{y}_j^{\text{mlp}} = \1[p_j \geq 0.5]$ and $\hat{y}_j^{\text{llm}}$ denote the classifier's and LLM's binary safety predictions, respectively.

The per-sample weight is then defined as:
\begin{equation}
    w_j =
    \begin{cases}
        \text{conf}_j \cdot (1 - u_j), & \text{if } \hat{y}_j^{\text{mlp}} = \hat{y}_j^{\text{llm}}, \\
        \text{conf}_j \cdot u_j,        & \text{if } \hat{y}_j^{\text{mlp}} \neq \hat{y}_j^{\text{llm}}.
    \end{cases}
    \label{eq:weight}
\end{equation}

\setlength{\abovedisplayskip}{7pt plus 2pt minus 5pt}
The intuition behind this weighting scheme is as follows. When the classification head and the LLM's self-assessment agree and the LLM exhibits low predictive uncertainty, the pseudo-label is maximally trustworthy, receiving a weight approaching $\text{conf}_j$. In the disagreement case, when both sources are confident in their respective but conflicting judgments, the weight is minimized, as the contradiction signals high sample ambiguity and the pseudo-label should contribute minimally to the training signal. This weighting mechanism thus establishes a soft arbitration between two complementary views of safety: the representation-based classifier and the LLM's generative self-assessment.

\subsection{Training objective}
\label{sec:training_objective}

With pseudo-label selection (the \hyperref[sec:pseudo_labeling]{Pseudo-Labeling with Consistency Regularization} section) and uncertainty weighting (the \hyperref[sec:uq_weighting]{Uncertainty-Weighted Pseudo-Labeling} section) defined, we state the full training objective. At each iteration, the model is optimized with respect to a combined loss consisting of a supervised term over the labeled set and an unsupervised term over the pseudo-labeled samples:
\begin{equation}
    \Ls = \Ls_{\text{sup}} + \evlambda_u \cdot \Ls_{\text{unsup}},
    \label{eq:objective}
\end{equation}
where $\evlambda_u$ controls the relative contribution of the unsupervised term.

The supervised loss is the standard binary cross-entropy (BCE) between the classifier's predictions and the ground-truth labels over a mini-batch $\gB_l$ sampled from $\train_l$:
\begin{equation}
    \Ls_{\text{sup}} = \frac{1}{|\gB_l|} \sum_{i \in \gB_l} \text{BCE}\!\left(f_{\vtheta}(\vh_i),\; y_i\right).
    \label{eq:supervised}
\end{equation}

The unsupervised loss is a per-sample weighted BCE over a mini-batch $\gB_u$ sampled from the pseudo-labeled set $\train_{\text{p}}$:
\begin{equation}
    \Ls_{\text{unsup}} = \frac{1}{|\gB_u|} \sum_{j \in \gB_u} w_j \cdot \text{BCE}\!\left(f_{\vtheta}(\vh_j),\; \hat{y}_j^{\text{p}}\right),
    \label{eq:unsupervised}
\end{equation}
where $\hat{y}_j^{\text{p}}$ is the pseudo-label from \eqref{eq:pseudo_label} and $w_j$ is the uncertainty-derived weight from \eqref{eq:weight}.

Both losses are summed before a single backward pass, and the optimizer applies a unified gradient update per step. As training proceeds, more pseudo-labels pass the confidence threshold, creating a curriculum effect that gradually expands the effective training set. Crucially, the entire framework operates externally to the LLM's inference pipeline, thereby fully preserving the model's general-purpose capabilities.

\backsection{Data availability}
\begingroup\raggedright
All datasets used in this study are publicly available.\par WildJailbreak is available at \url{https://huggingface.co/datasets/allenai/wildjailbreak}.\par JBB-Behaviors is available at \url{https://huggingface.co/datasets/JailbreakBench/JBB-Behaviors}.\par FigTxt is available at \url{https://github.com/leigest519/HiddenDetect/tree/main/data}.
\par\endgroup

\backsection{Code availability}
The source code for SURE is publicly available at \url{https://github.com/Dby52-04/SURE}.

\par\medskip
\noindent\small\textbf{Received:} 9 April 2026; \textbf{Accepted:} 6 July 2026;\\
\textbf{Published online:} 25 July 2026\\
\emph{npj Artificial Intelligence} \textbf{2}, 90 (2026). \url{https://doi.org/10.1038/s44387-026-00141-y}\par\normalsize

\clearpage
\begingroup
\interlinepenalty=10000
\expandafter\def\expandafter\UrlBreaks\expandafter{\UrlBreaks\do\-}
\bibliographystyle{sn-nature}
\bibliography{sn-bibliography}
\endgroup

\backsection{Acknowledgements}
Prepared by LLNL under Contract DE-AC52-07NA27344 and supported by the LLNL-LDRD Program under Project No. 24-ERD-058. This manuscript has been authored by Lawrence Livermore National Security, LLC under Contract No. DE-AC52-07NA27344 with the U.S. Department of Energy. The work at ANL is supported by Laboratory Directed Research and Development (LDRD) funding, provided by the Director, Office of Science, of the U.S. Department of Energy under Contract No. DE-AC02-06CH11357. The United States Government retains, and the publisher, by accepting the article for publication, acknowledges that the United States Government retains a non-exclusive, paid-up, irrevocable, world-wide license to publish or reproduce the published form of this manuscript, or allow others to do so, for United States Government purposes. The funders had no role in study design, data collection and analysis, the decision to publish, or the preparation of the manuscript.

\backsection{Author contributions}
H.L., J.D., K.X. and C.Y.\ designed the framework. H.L.\ carried out the experiments. J.Diff., S.M. and B.K.\ refined the framework. K.X.\ supervised the project. All authors contributed to reviewing the manuscript.

\backsection{Competing interests}
The authors declare no competing interests.

\backsection{Additional information}
\setlength{\parindent}{0pt}\setlength{\parskip}{5pt}
\textbf{Supplementary information} The online version contains supplementary material available at\\\url{https://doi.org/10.1038/s44387-026-00141-y}.

\textbf{Correspondence} and requests for materials should be addressed to Chenxi Yuan or Kaidi Xu.

\textbf{Reprints and permissions} information is available at \url{http://www.nature.com/reprints}

\textbf{Publisher's note} Springer Nature remains neutral with regard to jurisdictional claims in published maps and institutional affiliations.

\begingroup\raggedright\textbf{Open Access} This article is licensed under a Creative Commons Attribution-NonCommercial-NoDerivatives 4.0 International License, which permits any non-commercial use, sharing, distribution and reproduction in any medium or format, as long as you give appropriate credit to the original author(s) and the source, provide a link to the Creative Commons licence, and indicate if you modified the licensed material. You do not have permission under this licence to share adapted material derived from this article or parts of it. The images or other third party material in this article are included in the article's Creative Commons licence, unless indicated otherwise in a credit line to the material. If material is not included in the article's Creative Commons licence and your intended use is not permitted by statutory regulation or exceeds the permitted use, you will need to obtain permission directly from the copyright holder. To view a copy of this licence, visit \url{http://creativecommons.org/licenses/by-nc-nd/4.0/}.

\par\endgroup\medskip\noindent\copyright~The Author(s) 2026

\end{document}